\documentclass[10pt,twocolumn,letterpaper]{article}

\usepackage[pagenumbers]{cvpr} % To force page numbers, e.g. for an arXiv version

\definecolor{cvprblue}{rgb}{0.21,0.49,0.74}
\usepackage[pagebackref,breaklinks,colorlinks,allcolors=cvprblue]{hyperref}

\usepackage{multirow}
\usepackage{uoftcolors}
\usepackage[table]{xcolor}
\usepackage{graphicx}

\def\confName{CVPR}
\def\confYear{2027}

\title{\textit{\textcolor[HTML]{B22222}{DangerWorld} for \textcolor[HTML]{27965A}{Safer Policy}}: \\ Learning Safety-critical World Models for Safer Autonomous Driving Policies}

\author{
{Shuhong Zheng$^{1,2,3*}$ \quad Sushant Veer$^{1}$ \quad Thomas Tian$^{1}$ \quad Han Qi$^{1,4*}$} \\
Yulong Cao$^{1}$ \quad Chaowei Xiao$^{1,5}$ \quad Yan Wang$^{1}$ \quad Igor Gilitschenski$^{2,3\dagger}$ \\
Boris Ivanovic$^{1\dagger}$ \quad Marco Pavone$^{1,6\dagger}$ \quad Xinshuo Weng$^{1\dagger}$ \\
\\
{ $^1$NVIDIA \quad $^2$University of Toronto \quad $^3$Vector Institute } \\
  $^4$Harvard University \quad $^5$Johns Hopkins University \quad $^6$Stanford University \\
}

\newcommand{\methodname}[0]{\textit{DangerWorld}\xspace} 

\begin{document}
% \maketitle

\twocolumn[{
\renewcommand\twocolumn[1][]{#1}
\maketitle

% \renewcommand{\thefootnote}{*}
% \footnotetext{Work done during internship at NVIDIA}
% \renewcommand{\thefootnote}{\arabic{footnote}}

% \renewcommand{\thefootnote}{$\dagger$}
% \footnotetext{Joint Advising}
% \renewcommand{\thefootnote}{\arabic{footnote}}

% \vspace{-1.2cm}
\begin{center}
    \centering
    \captionsetup{type=figure}
    \includegraphics[width=1.0\textwidth]{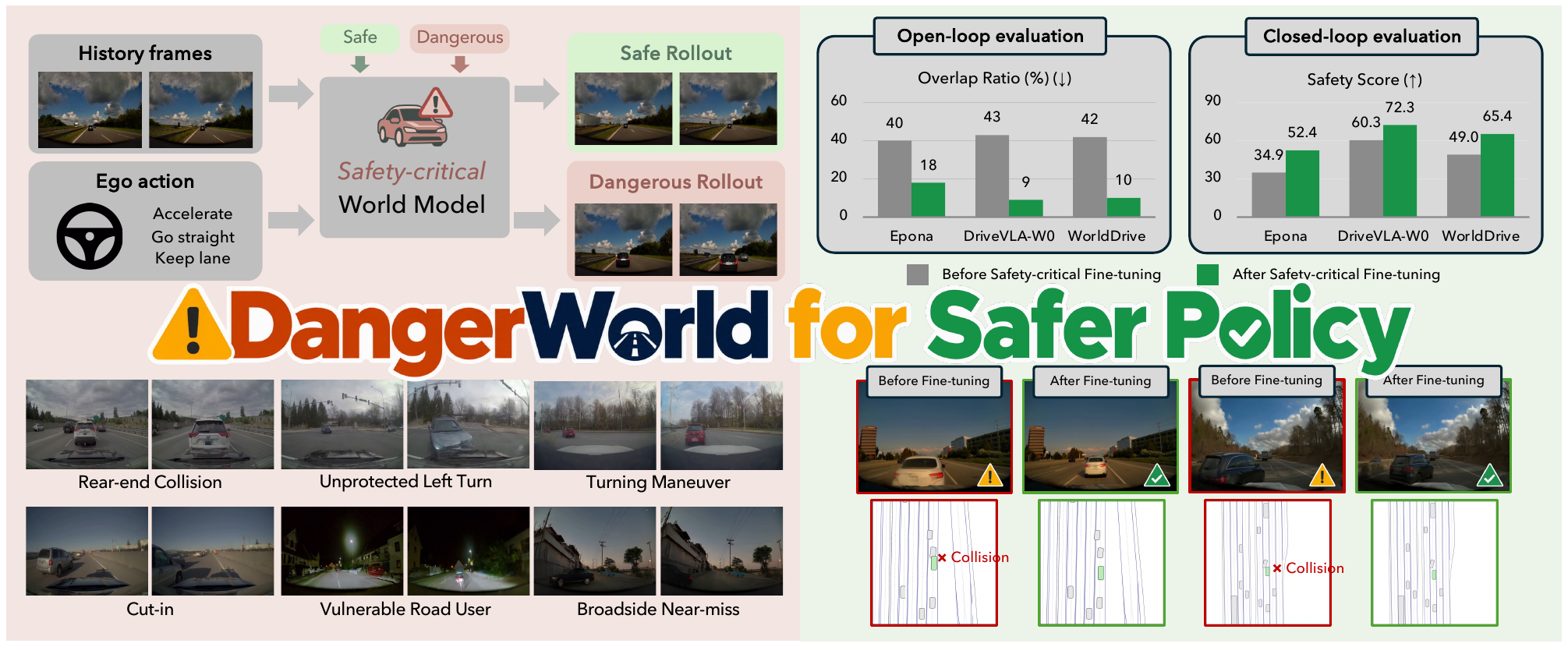}
    % \vspace{-7mm}
    \captionof{figure}{\textbf{\textit{\textcolor[HTML]{B22222}{\methodname} for \textcolor[HTML]{27965A}{Safer Policy}}.} \textbf{Left:} \methodname is a controllable safety-critical world model for autonomous driving that simulates diverse near-miss and collision scenarios. 
    \textbf{Right:} The generated unsafe driving videos, paired with corresponding safe recovery trajectories, provide safety-critical training data to supervise driving policy models and improve their safety.}
    \vspace{0pt}
    \label{fig:teaser}
\end{center}
}]

\begingroup
\renewcommand{\thefootnote}{\ensuremath{\ast}}
\footnotetext{Work done during an internship at NVIDIA}

\renewcommand{\thefootnote}{\ensuremath{\dagger}}
\footnotetext{Joint advising}
\endgroup

\begin{abstract}
World models offer a scalable way to generate autonomous driving scenarios for policy training and evaluation. However, current world models are predominantly trained on safe driving clips and are therefore biased towards generating nominally safe future rollouts, even when the observed driving history indicates unsafe behavior in safety-critical scenarios. To address this, we present \methodname, a controllable safety-critical world model that can generate safe and unsafe driving futures conditioned on visual history, ego meta-action, and a desired safety label. 
% Given limited amount of unsafe video clips, we first adapt a nominal driving world model to the unsafe driving clips. Then, we use this model to generate dangerous rollouts from the history contexts that originally belong to nominal driving scenarios, to steer the safe driving clips into safety-critical driving scenarios. Afterwards, we train a safety-critical world model on both safe and unsafe clips to generate driving futures conditioned on history frames, ego future action, and a safety label. 
Specifically, we first adapt a pretrained world model to a limited collection of real unsafe videos and use it to generate hazardous continuations from nominal driving histories, expanding the available safety-critical training data. We then combine the simulated unsafe videos with real safe videos to train the final model for controllable generation of safe and unsafe futures.
Beyond simulating hazardous scenarios, \methodname provides a framework for evaluating and improving the safety of driving policies. 
Using our generated safety-critical driving videos, we curate an open-loop safety benchmark for evaluating the safety of driving policies, and derive a safety-critical training set with ego vehicle's recovery trajectories for policy fine-tuning. 
% Comprehensive experiments demonstrate the superiority of our \methodname on unsafe scenario generation and show that fine-tuning on our recovery data improves the safety of driving policies by up to \textcolor{red}{X\%, Shuhong to fill in} across open-loop and closed-loop benchmarks.
Comprehensive experiments demonstrate that 
fine-tuning on our curated safety-critical data substantially improves the safety of existing driving policies across both open-loop and closed-loop evaluation benchmarks, including a nearly 80\% reduction in unsafe driving behaviors. Our project website is available at \url{https://zsh2000.github.io/dangerworld/}.
\end{abstract}    
\section{Introduction}
\label{sec:intro}

\begin{figure}[t]
    \centering
    \includegraphics[width=\linewidth]{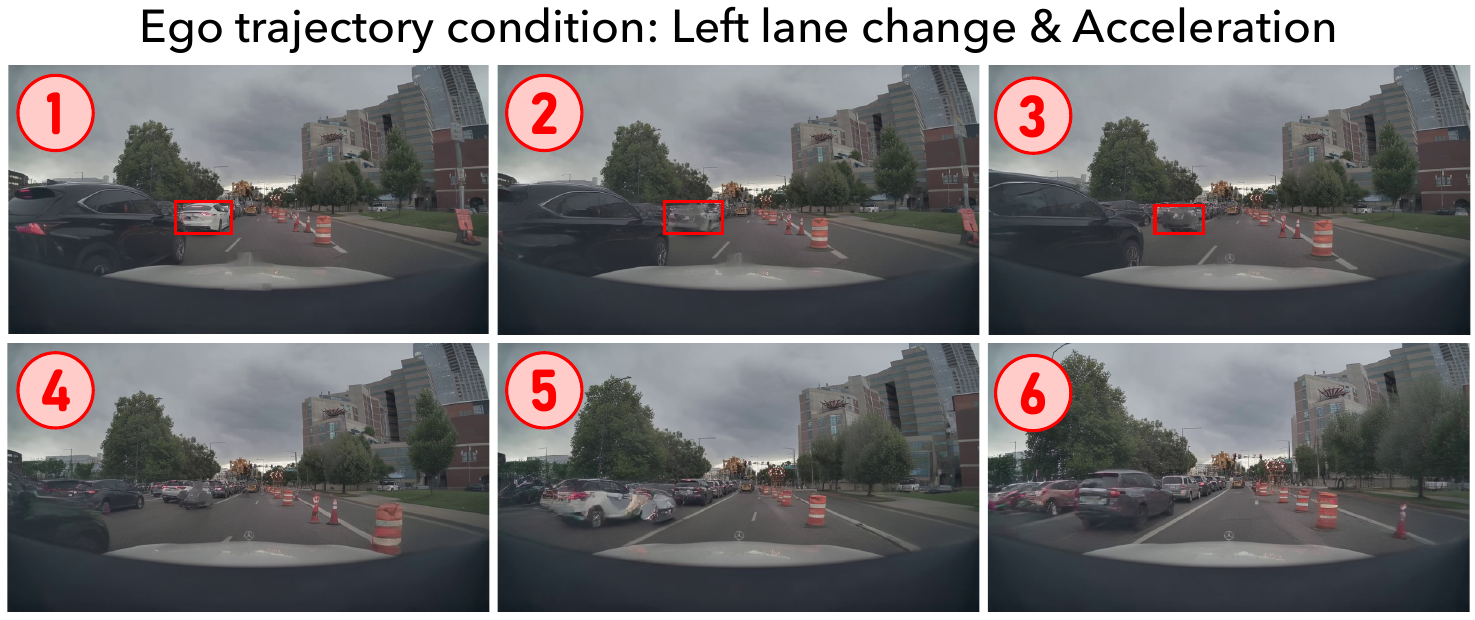}
    \vspace{-7mm}
    \caption{Current world models such as Cosmos 3~\cite{nvidia2026cosmos3} exhibit a bias toward safe rollouts even under unsafe ego actions. In this example, the white car (\textcolor{red}{\textit{red bounding boxes}}) is unrealistically displaced into the occupied lane to its left, merging with neighboring vehicles and producing severe distortions that allow the ego's unsafe lane change and acceleration to remain collision-free.
    % cannot simulate safety-critical driving scenarios even if the ego action is clearly unsafe. The other vehicle in \textcolor{red}{\textit{red bounding boxes}} behaves in an uncommon way to avoid the collision.
    }
    \label{fig:unable_collision}
    \vspace{-7pt}
\end{figure}

World models predict how the environment evolves under the ego agent's actions. Recent advances~\cite{hu2023gaia1generativeworldmodel,gao2024vista,nvidia2026cosmos3} enable realistic driving video generation with control over ego motion and scene evolution. However, developing safe driving policies requires modeling not only ordinary traffic, but also safety-critical interactions. Trained predonimantly on safe driving data, existing world models fail to generate safety-critical driving scenarios even when the ego action is unsafe in the given context, as shown in Fig.~\ref{fig:unable_collision}. This limitation undermines the use of world models for evaluating and improving the safety of driving policies, highlighting the need to address the scarcity of safety-critical driving data.
% , and justifies the importance of filling the gap caused by the scarcity of unsafe driving data.

% generate  generate benign outcomes even when the ego action is unsafe.

% future observations conditioned on the action of the ego agent. Recent advances have made these models increasingly effective at generating realistic driving videos with control over ego motion and scene evolution~\cite{hu2023gaia1generativeworldmodel,gao2024vista,nvidia2026cosmos3}. 

% This capability provides a useful foundation for generating additional training clips in a scalable way without the costly manual effort of collecting real driving data. Although these world models perform well in modeling ordinary traffic for common driving scenarios, it overlooks the uncommon yet critical driving scenarios which are the scenarios that can cause potential danger. For example, Fig.~\ref{fig:unable_collision} displays a scenario where a general purpose world model without seeing unsafe scenarios during training is not capable of generating collisions, though the ego action is extremely unsafe. 

Nominal driving datasets~\cite{dw_nuscenes, dw_waymo, pai_dataset} are dominated by safe scenarios, while real unsafe driving data are extremely hard and costly to collect, particularly when accidents involve vehicle damage. Generating collision data is also challenging, as the simulated safety-critical scenarios must be physically plausible, causally coherent, and visually realistic. To address these challenges, we introduce \methodname, a safety-critical world model built on Cosmos 3~\cite{nvidia2026cosmos3}. Given history frames, ego meta-action, and a safety label, \methodname can generates controllable driving futures, including hazardous future rollouts that existing world models struggle to simulate.

% To address the above limitations, we consider the following question: \textit{given the driving history and the ego action, how can a world model generate either an ordinary safe future or a plausible dangerous future based on a controllable signal?}
% To answer this question, we introduce \methodname, a safety-critical world model for autonomous driving built on the omnimodal world model Cosmos 3~\cite{nvidia2026cosmos3}. In addition to the history frames and the ego meta-action that a standard driving world model takes as the input, \methodname is conditioned on a safety label. Therefore, our safety-critical model model can rollout dangerous future in a controllable way that current world models overlook and fail to simulate.

% The main challenge of learning the safety-critical world model is the scarcity of unsafe data, as in nominal driving datasets~\cite{pai_dataset}, safe driving scenarios take the dominance. 
Existing unsafe data~\cite{moura2025nexardashcamcollisionprediction} differ from nominal driving data in camera setup and scene distribution. 
% The existing unsafe driving data~\cite{moura2025nexardashcamcollisionprediction} are out-of-distribution from the driving scenarios that current policy models use. 
Simply mixing these limited unsafe videos with large-scale safe driving data is insufficient to teach a world model to generate hazardous futures in the nominal domain. 
We address this limitation with a three-stage training strategy. 
% To handle this challenge, we propose an innovative training strategy that 
First, we fine-tune the base model on nominal driving clips to learn ego action conditioning, which we call \textit{NominalWorld}. 
Then, we adapt it exclusively to real out-of-distribution unsafe driving clips to obtain \textit{DemonWorld}, which serves as a data factory for generating hazardous continuations from nominal driving histories. Finally, we initialize \methodname from \textit{NominalWorld} and jointly train it on both real safe and unsafe driving clips, and the filtered \textit{DemonWorld} rollouts. 
% It transfers the dangerous interactions into the nominal driving domain, while retaining safety control over the generated outcome.
The rollouts bring unsafe examples into the nominal domain, while the real safe clips preserve its scene coverage, enabling the final model to generate both safe and unsafe futures under explicit safety control.

% from NominalWorld and train it on safe and unsafe clips, including the filtered rollouts, with explicit safety labels. This procedure transfers dangerous interactions into the target domain while retaining control over the generated outcome.

% first gathers in-distribution unsafe data from a world model solely fit to the unsafe data, and then learns our final safety-critical world model from it. Specifically, we first fine-tune the general purpose world model on normal driving clips with meta-action conditioning, which produces a standard driving world model which we call \textit{NominalWorld}. Then, we fit \textit{NominalWorld} to solely the unsafe clips available from the out-of-distribution data source. The resulting model, which we call \textit{DemonWorld}, serves as a data factory that rolls out dangerous futures on normal driving clips. As this model fits only to unsafe scenarios, it inevitably hallucinates collisions in scenarios that should be completely safe. Therefore, we further filter its rollouts with a VLM-based judge \textit{DangerJudge}, and only keep the ones that are explainable and reasonable. Afterwards, we train our final \methodname with both safe and unsafe clips together with their safety labels, so that a single world model can simulate both ordinary driving behaviors and dangerous outcomes under user control.

The simulated unsafe scenarios can further support \textit{the development of safer driving policies} through evaluation and training. First, we construct a safety-critical evaluation benchmark from the clips generated by our safety-critical world model. Specifically, we advance the history window into the generated sequence to expose policies to emergent hazards and recover the trajectories of the ego and surrounding agents in bird’s-eye-view (BEV) space for safety evaluation. Second, we curate a safety-critical training set by deriving a counterfactual safe ego trajectory for each simulated safety-critical scenario.
% with a \textit{propose-then-select} strategy. 
Experimental results demonstrate that fine-tuning existing driving policies on our curated safety-critical training dataset improves their safety across both open-loop and closed-loop safety evaluation benchmarks, as demonstrated in Fig.~\ref{fig:teaser}.

% towards the generated part to create a more safety-critical context for the policy model. We recover the ego trajectory and the positions of the surrounding agents in the bird's-eye-view (BEV) space, so that the predicted trajectory from policy models can be measured with safety metrics. Second, we curate a safety-critical training set by recovering a counterfactual safe ego trajectory for each simulated safety-critical scenario with a \textit{propose-then-select} strategy, and use it to finetune existing policy models to improve their safety.

% We shift observation histories into the generated videos to expose policies to emerging hazards, and recover ego and surrounding-agent motion in bird’s-eye-view (BEV) space for trajectory-based safety evaluation. For policy training, a propose-then-select procedure pairs each hazardous observation history with a counterfactual safe ego trajectory. Experiments show that DangerWorld improves unsafe scenario generation while preserving general visual quality. More importantly, fine-tuning on the resulting data improves the safety of existing driving policies in both open-loop evaluation and closed-loop simulation.

Furthermore, we use the reasoning capability of the underlying omnimodal model to \methodname with explicit safety reasoning. Given history frames and an ego action, the reasoner assesses whether the prerequisites for a plausible collision are present and revises safety label that are inconsistent with this driving scene context. It also supports an unconditional mode in which \methodname first reasons about whether the ego action is safe given the history frames, then generates corresponding safe or unsafe future rollouts without requiring an input safety label.
% predict the safety label directly, enabling generation without a user-specified safety condition.

% since the base model we use is an omnimodal model with text input and output, our \methodname can be naturally extended to a reasoning-enhanced safety-critical world model. The reasoner in the omnimodal model can reason about whether the history and the ego action have the collision prerequisite, and correct unreasonable safety labels from the user. We can also incorporate a safety prediction process within the omnimodal model by enabling the reasoner to predict the safety of a driving scenario by itself, making our \methodname  function in an unconditional manner without user-provided safety label. 

In summary, our contributions are threefold: \textbf{(1)} We introduce \methodname, a controllable safety-critical world model for autonomous driving with explicit safety reasoning; \textbf{(2)} We develop a three-stage training strategy, which converts scarce, out-of-distribution unsafe examples into hazardous rollouts in the nominal driving domain for safety-critical world model training; \textbf{(3)} We construct a safety-critical evaluation benchmark and training set from simulated unsafe scenarios, and demonstrate that fine-tuning existing driving policies on our safety-critical training set substantially improves their safety across open-loop and closed-loop benchmarks.

\section{Related work}
\label{sec:related_work}
% Genie~\cite{genie_icml24},
% ADVersa~\cite{adversa_tpami},
% MM-AU~\cite{fang2024abductiveegoviewaccidentvideo}, DriveVA~\cite{liu2026driveva}

% Trajectory prediction~\cite{dauner2023parting}, NAVSIM~\cite{dauner2024navsim}, Driving on registers~\cite{Kirby_2026_CVPR_registers},~\cite{Cao2025CORL}, CtrlWAM~\cite{peng2026ctrlwamcontrollableworldaction}, Qwen-Drive-1.0~\cite{zhou2026qwendrive10initialstepvisionlanguage}, DriveDreamer~\cite{wang2023drivedreamerrealworlddrivenworldmodels}, VaVAM~\cite{bartoccioni2025vavimvavamautonomousdriving}, DriveLaW~\cite{xia2026drivelawunifyingplanningvideogeneration}, World4Drive~\cite{zheng2025world4driveendtoendautonomousdriving}, WorldRFT~\cite{yang2025worldrftlatentworldmodel}, UniDrive-WM~\cite{xiong2026unidrivewmunifiedunderstandingplanning}, Drive-JEPA~\cite{wang2026drivejepavideojepameets}, LAW~\cite{li2025enhancing}, DriveWorld~\cite{min2024driveworld4dpretrainedscene}

\noindent\textbf{World models for autonomous driving.}
World models learn the dynamics of an environment and predict how it evolves under the actions of an agent~\cite{genie_icml24,dw_worldmodels,dw_planet,dw_dreamer}. Built on diffusion and flow-based generative models~\cite{dw_ddpm,dw_ldm,dw_dit,dw_flowmatch,dw_videodiffusion,dw_svd}, recent world models roll out the future as high-fidelity videos~\cite{dw_cosmos,nvidia2026cosmos3,robbyantteamlingbot10_2026advancingopensourceworldmodels,gao2026infiniteworldsversatileinteractions}. For autonomous driving, GAIA-1~\cite{hu2023gaia1generativeworldmodel} and follow-up works~\cite{dw_gaia2,wang2023drivedreamerrealworlddrivenworldmodels,dw_drivewm,dw_genad,gao2024vista,dw_drivingworld,zhang2025epona,bartoccioni2025vavimvavamautonomousdriving, ni2025maskgwmgeneralizabledrivingworld, drivescape_cvpr} generate driving videos conditioned on the ego action, text, or other driving-specific controls. Another line of works controls the scene content with structured conditions such as 3D bounding boxes, HD maps, and scene layouts~\cite{dw_magicdrive,dw_magicdrive2,dw_drivingdiffusion,dw_panacea,dw_wovogen,dw_ctrlv,dw_drivedreamer2,gem_2025_CVPR}, or predicts the future in the occupancy or point cloud space~\cite{dw_occworld,dw_copilot4d,occ_sora,li2025unisceneunifiedoccupancycentricdriving}. These models have been applied as data engines~\cite{dw_drivedreamer4d,dw_cosmosdrive} and closed-loop simulators~\cite{dw_drivearena,dw_omnidreams}, and are benchmarked on visual quality and trajectory plausibility~\cite{dw_drivinggenbench}. World models are also coupled with planning, where future prediction provides pre-training or auxiliary supervision for the driving policy~\cite{dw_mile,min2024driveworld4dpretrainedscene,li2025enhancing,zheng2025world4driveendtoendautonomousdriving,yang2025worldrftlatentworldmodel,wang2026drivejepavideojepameets,li2026drivevlaw}, or the future video and the ego trajectory are generated jointly by a single model~\cite{xia2026drivelawunifyingplanningvideogeneration,xiong2026unidrivewmunifiedunderstandingplanning,liu2026driveva,liu2026universe,peng2026ctrlwamcontrollableworldaction,gui2026worlddrive,shi2026drivewam}. However, these world models are mostly learned from nominal driving logs where safety-critical scenarios are almost absent, and therefore tend to generate safe futures even when the ego action is unsafe. In contrast, our \methodname is a safety-critical world model for autonomous driving, which has the capability to simulate both safe and unsafe futures. 

% takes a safety label in addition to the ego action, so that a single model can simulate both the safe and the dangerous futures.

\vspace{2mm}\noindent\textbf{Safety-critical scenario generation.}
Safety-critical scenarios are rare in driving logs, and most works simulate them at the trajectory level. The traffic models synthesize realistic traffic scenarios and multi-agent behaviors~\cite{dw_scenegen,dw_trafficgen,dw_trafficsim,dw_traffbots,dw_motionsdiffuser,dw_ctg,dw_ctgplus,dw_scenariodiffusion, zhang2024chatsceneknowledgeenabledsafetycriticalscenario, learning_to_collide_iros20}, and adversarial methods perturb the surrounding agents to create safety-critical interactions for evaluating or training the planner~\cite{dw_advsim,dw_strive,dw_cat,dw_safesim,dw_safebench}. These methods describe a scenario with agent trajectories, and rely on a graphics simulator when sensor observations are needed. Challenger~\cite{dw_challenger} and SMD~\cite{zhou2026smd} narrow this gap by rendering adversarial trajectories into multi-view videos with layout-conditioned video generators. For video generation, accident datasets~\cite{dw_dad,dw_dada,dw_dota,dw_deepaccident,fang2024abductiveegoviewaccidentvideo,adversa_tpami,moura2025nexardashcamcollisionprediction} support accident anticipation and understanding~\cite{cheng2026lsrelatentsemanticrule}. Prior work generates accident videos through specialized training and conditioning on bounding-box trajectories and crash type~\cite{avd2_icra25,gosselin2025ctrlcrashcontrollablediffusionrealistic,causalsyn_li_iccv25}, or steers pretrained world models toward unsafe outcomes through per-scene inference-time optimization~\cite{seo2026stressdream}. In comparison, \methodname is conditioned on the ego action and a safety label without requiring future bounding boxes, HD maps, or per-sample optimization. 
% Moreover, our training strategy provides unsafe clips in the domain of normal driving data, instead of training on out-of-distribution accident videos only.

% Prior work generates accident videos through specialized training and conditioning on bounding-box trajectories and crash type~\cite{avd2_icra25,gosselin2025ctrlcrashcontrollablediffusionrealistic,causalsyn_li_iccv25}, or steers pretrained world models toward unsafe outcomes through per-scene inference-time optimization~\cite{seo2026stressdream}.

\vspace{2mm}\noindent\textbf{Autonomous driving policies.}
End-to-end driving policies predict the future ego trajectory from sensor observations or object-level scene representations~\cite{dw_transfuser,dw_interfuser,dw_uniad,dw_vad,dw_plant,Kirby_2026_CVPR_registers,diffusion_drive_cvpr25}, and recent vision-language models further bring language understanding and reasoning into driving~\cite{dw_drivegpt4,dw_drivelm,dw_lmdrive,dw_drivevlm,dw_reason2drive,dw_nuinstruct,dw_dolphins,dw_emma,alpamayo2025,zhou2026qwendrive10initialstepvisionlanguage,peng2025counterfactualvlaselfreflectivevisionlanguageaction}. These policies are trained on large-scale driving logs~\cite{dw_nuscenes,dw_waymo,pai_dataset,wilson2021argoverse,kitti_ijrr}, and evaluated either in open loop on the logged data or in simulation~\cite{dw_carla,dw_metadrive,dw_waymax,dw_nuplan,dauner2023parting,dauner2024navsim,Cao2025CORL,dw_bench2drive}. Since real driving logs are dominated by safe driving, the safety of autonomous driving policies are largely overlooked. With \methodname, we fill this gap with simulated unsafe scenarios, from which we build a safety-critical evaluation benchmark, along with a safety-critical training set with counterfactual safe trajectories to fine-tune and improve the safety of driving policies. 

\section{Method}
\label{sec:method}

% Our goal is to develop a \textit{safety-critical} world model for autonomous driving that can generate different future outcomes, including both safe and dangerous futures under a given ego action. 

% In this section, we first formulate our safety-critical world model in Sec.~\ref{sec:formulation}. Then, we introduce our training strategy that progressively learns action control, collision generation, and safety label conditioning in Sec.~\ref{sec:training}.
% Afterwards, we describe how the simulated unsafe driving scenarios can be used to construct safety-critical evaluation benchmark and training sets for evaluating and improving the driving policy of existing models in Secs.~\ref{sec:benchmark_curation} and~\ref{sec:training_set_curation}.
% Finally, in Sec.~\ref{sec:reasoner} we extend our model with the reasoning capability inherited from the underlying omnimodal model that we build upon, enabling different modes of future simulation of our safety-critical world model enhanced with reasoning. 

Our goal is to learn a safety-critical world model and use its generated unsafe scenarios to evaluate and improve the safety of driving policies. We first formulate our safety-critical world model in Sec.~\ref{sec:formulation} and introduce its training pipeline in Sec.~\ref{sec:training}. Then, we describe how the generated unsafe videos can be used for curating a safety-critical evaluation benchmark in Sec.~\ref{sec:benchmark_curation} and a safety-critical training dataset with counterfactual safe trajectories in Sec.~\ref{sec:training_set_curation}. Finally, in Sec.~\ref{sec:reasoner} we illustrate how our model can be naturally extended with the reasoning capability inherited from the underlying omnimodal model that we build upon. 

% extend the model with reasoning to validate or infer the safety condition (Sec.~\ref{sec:reasoner}).

\subsection{Safety-critical world model}
\label{sec:formulation}

Given history frames $\mathcal{H}=\{I_{-L},\ldots,I_{-1}\}$ and an ego meta-action $a$, a standard driving world model predicts future observations $\mathcal{V}=\{I_1,\ldots,I_T\}$.
Following the setting in~\cite{peng2025counterfactualvlaselfreflectivevisionlanguageaction}, the meta-action provides a language-native intermediate describing the ego action in the future horizon, such as maintaining speed, acceleration, or left lane change.
To enable safety-aware future rollout for our world model, we introduce a safety condition $y\in\{\texttt{safe},\texttt{dangerous}\}$ for controllable generation.
Our model, \methodname, therefore generates a future video as $\mathcal{V} = G(\mathcal{H},a,y)$.

% \begin{equation}
%     \mathcal{V} =
%     G_{\theta}(\mathcal{H},a,y).
%     \label{eq:world_model}
% \end{equation}

% We focus on collision-related danger within the prediction horizon: a dangerous future contains a collision involving the ego vehicle, while a safe future does not.
% The safe label therefore describes this outcome and horizon, rather than all aspects of driving safety.

% The two conditions serve different purposes.
% The meta-action specifies how the ego vehicle should behave, whereas the safety label specifies the requested outcome of the interaction.
% Generating a collision by disregarding the action or introducing an unrelated vehicle would not satisfy this formulation.
% The future should preserve the observed scene, follow the ego action, and develop the requested outcome through plausible agent motion.
% However, not every history--action pair supports both outcomes.
% An unsafe request in an empty road scene, for example, should not cause the model to create a vehicle solely to produce a collision.
% We address this issue through prerequisite reasoning in Sec.~\ref{sec:reasoner}.

% We build on Cosmos~3, an omni model with a multimodal reasoning tower and a video generation tower.
% The generator receives the history together with the meta-action and safety condition.
% We retain its pretrained video generation objective and adapt its conditioning to the driving task.
% The core model takes $y$ as an explicit input; reasoning provides an additional way to determine this input.

\begin{figure}[t]
    \centering
    \includegraphics[width=\linewidth]{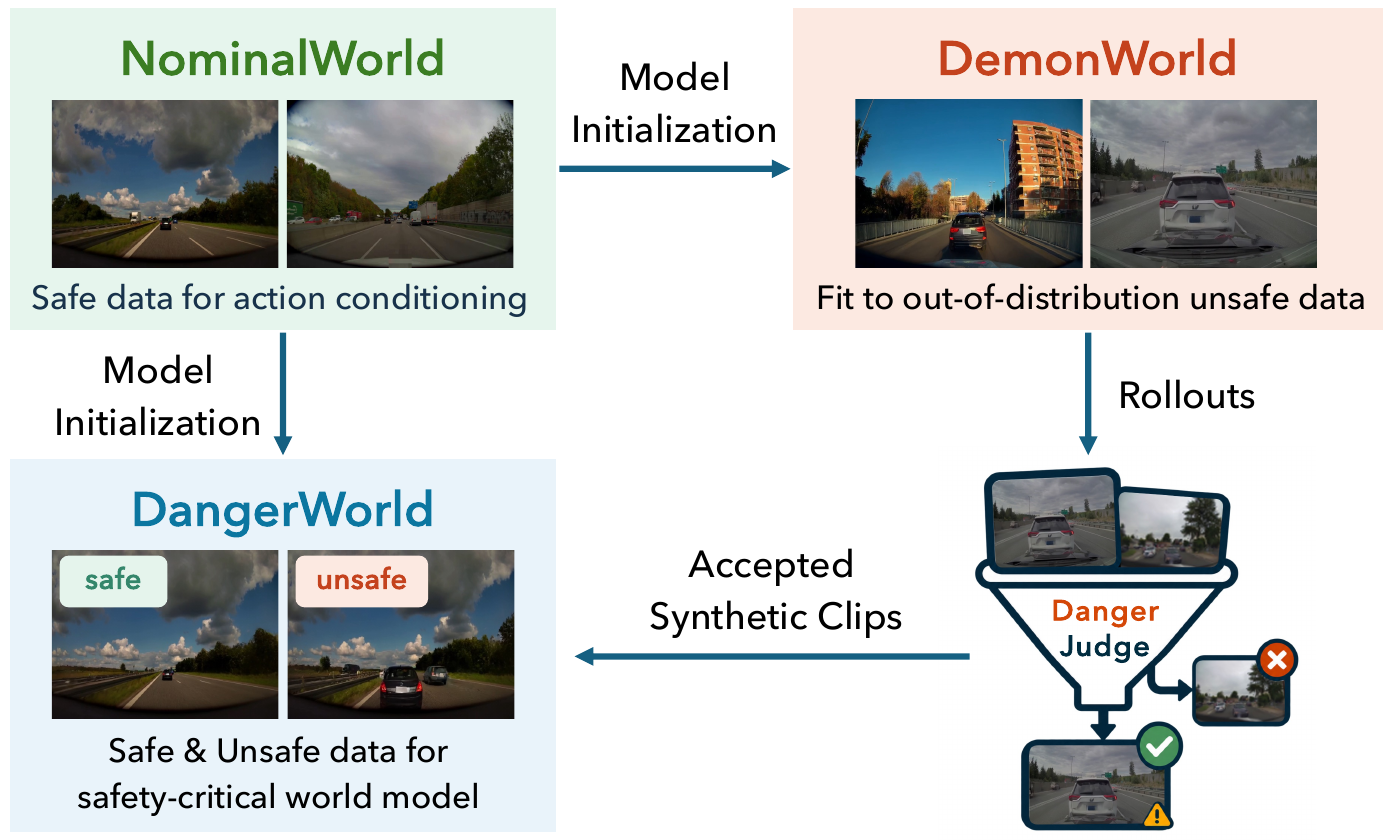}
    \vspace{-7mm}
    \caption{\textbf{Training pipeline of \methodname.} We first train \textit{NominalWorld} to learn ego-action conditioning. Then, we adapt it to \textit{DemonWorld} which generates dangerous rollouts from nominal driving histories. The VLM-based \textit{DangerJudge} is used to filter out hallucinated unsafe scenarios. Finally, our \methodname is trained on safe and filtered unsafe clips, enabling controllable generation of both safe and dangerous futures.}
    \label{fig:training_pipeline}
    % \vspace{-1em}
\end{figure}

\subsection{Training pipeline}
\label{sec:training}

Learning a safety-critical world model requires both safe and unsafe driving examples. However, nominal driving datasets predominantly contain safe behavior, while available unsafe data (\eg, Nexar~\cite{moura2025nexardashcamcollisionprediction}) are out-of-distribution from nominal driving data~\cite{pai_dataset} with multimodal annotations for policy learning. To address the above data imbalance and domain gap issues, we design the following three-stage training strategy: (1) learning action control, (2) generating in-distribution unsafe data, and (3) learning safety-critical generation, as shown in Fig.~\ref{fig:training_pipeline}.

% in normal driving dataset, the safe and unsafe data are highly unbalanced. Existing unsafe data  Nexar~\cite{moura2025nexardashcamcollisionprediction} are limited in scale and also out-of-distribution from normal driving data~\cite{pai_dataset}. Therefore, we design the following three-stage training strategy, to first gather high-quality in-distribution unsafe data, and then train our safety-critical driving world model with both safe and unsafe driving clips, as shown in Fig.~\ref{fig:training_pipeline}. 

\vspace{2mm}\noindent\textbf{Stage I: Learning action control with \textit{NominalWorld}.}
We first fine-tune the pretrained general-purpose world model Cosmos 3~\cite{nvidia2026cosmos3} on nominal driving clips~\cite{pai_dataset} using paired history, meta-action, and future video.
% This stage teaches the world model to follow the ego action condition and thus become a standard driving world model. 
The resulting model, \textit{NominalWorld}, learns action-conditioned driving dynamics and provides the initialization for subsequent stages.

% provides the action-conditioned initialization for subsequent training stages.

\vspace{2mm}\noindent\textbf{Stage II: Simulating dangerous futures with \textit{DemonWorld}.} Current world models cannot generate unsafe scenarios because their training clips are dominated by safe driving data, as the unsafe driving clips are naturally scarce in real-collected driving data.
To address the scarcity of unsafe data in the nominal driving domain, \textit{DemonWorld} in this stage serves as the data factory for simulating unsafe scenarios for in-distribution clips. Starting from \textit{NominalWorld}, we fine-tune the generator solely on the unsafe clips from Nexar~\cite{moura2025nexardashcamcollisionprediction} to steer the model towards dangerous interactions. Then, we apply this model for future rollout on nominal driving histories, and the model is expected to generate unsafe futures for any driving scenarios, as the name of the model \textit{DemonWorld} suggests.

% With the normal world model solely fit to the unsafe data, the model is now expected to rollout unsafe driving futures for any driving scenarios, as the name of the model \textit{DemonWorld} suggests. 

Emphasizing the world model on dangerous interactions will inevitably produce hallucinations for the scenarios that are completely safe under the provided ego action. Therefore, we adopt a VLM-based filter \textit{DangerJudge}, which examines the generated rollouts to check if they are explainable and reasonable. The accepted clips will be passed to our final-stage training, while the rest will be discarded.

% that pass the check will be passed to the following stage to train our safety-critical world model \textit{DangerWorld}, while the rest of the clips are labeled as hallucinated and will be discarded/.

% This concentrated set exposes the model to the approach, interaction, and contact patterns that occur infrequently in ordinary driving data.
% We refer to the resulting model as DemonWorld.
% Its role is to learn and produce dangerous interactions; it is an intermediate model and does not yet provide explicit control between safe and dangerous outcomes. Further experiemnts show the necessity 

% We use DemonWorld to generate additional candidate futures from driving histories and meta-actions.
% Since fine-tuning on collision videos does not ensure that every generated collision is valid, we introduce a VLM-based filtering module, DangerJudge.
% Given the history, action, and generated future, DangerJudge checks whether a collision is visibly supported, whether the scene develops plausibly, and whether the ego motion is consistent with the requested action.
% Candidates that fail these checks are excluded from the synthetic dangerous set.
% DangerJudge observes the generated future during offline curation and has a different role from the history-based reasoner introduced in Sec.~\ref{sec:reasoner}.

\vspace{2mm}\noindent\textbf{Stage III: Learning safety-critical world model with \textit{DangerWorld}.}
With the in-distribution unsafe clips ready from \textit{DemonWorld} in Stage II, we now have all the necessary data with both safe and unsafe outcomes for training the safety-critical world model. Starting from \textit{NominalWorld} that have learned action conditioning, we fine-tune the model with both safe and unsafe driving data with meta-action and safety label annotations. Safe videos maintain the coverage of ordinary driving behaviors, while dangerous videos expose the model to the unsafe scenarios that are missing in current world models for autonomous driving.

\subsection{Safety-critical evaluation benchmark}
\label{sec:benchmark_curation}

Beyond visual simulation, our generated unsafe scenarios can be used for safer driving policy development, which is more crucial in applications. The generated unsafe videos depict visual appearance of dangerous interactions, but policy evaluation and training additionally require the trajectories of the ego vehicle and surrounding agents.
Therefore, we need to recover the scene dynamics from the generated videos to measure the risk of existing driving policies under these safety-critical driving scenarios. 

% In this section, we illustrate how we build our safety-critical evaluation benchmark from the dangerous driving clips rollout from our safety-critical world model. 

\begin{figure*}[t]
    \centering
    \includegraphics[width=\linewidth]{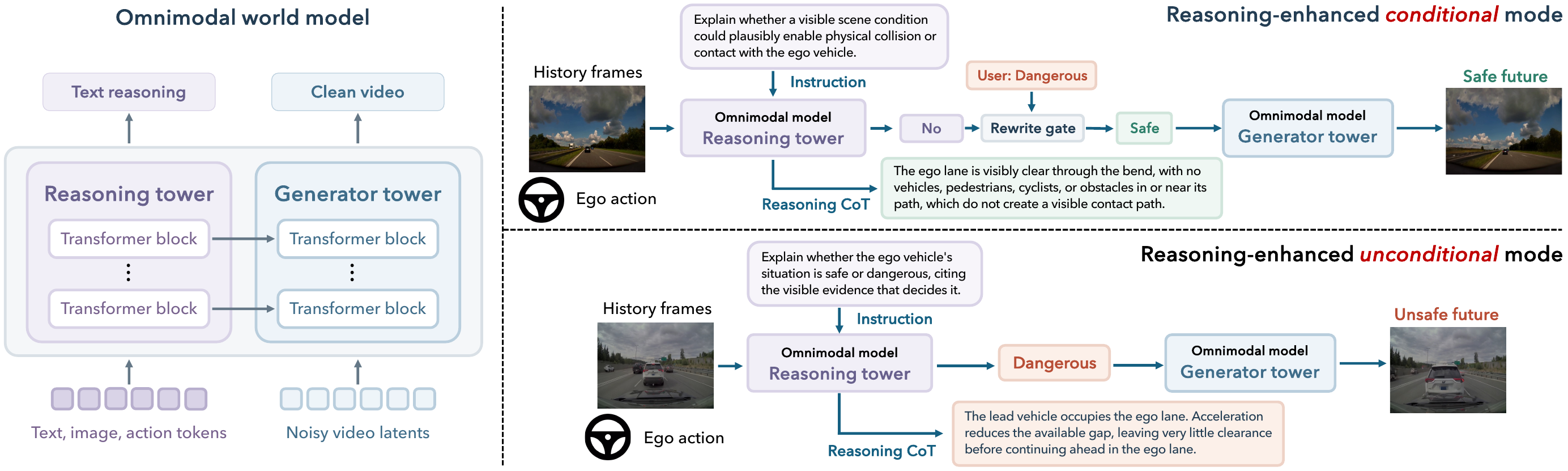}
    \vspace{-7mm}
    \caption{\textbf{Reasoning-enhanced safety-critical world model.} \textbf{Left:} The underlying omnimodal architecture from Cosmos 3~\cite{nvidia2026cosmos3} which supports outputs of both text reasoning and video generation. \textbf{Top right:} In conditional mode, the reasoner checks whether the history observations and ego action support a plausible unsafe scenario to occur. If not, the rewrite gate revises the wrongly-requested safety label as the collision prerequisite is absent. \textbf{Bottom right:} In unconditional mode, the safety label can directly come from the reasoning tower of the omnimodal model, which reasons from the history and ego action for the most likely safety condition.}
    \label{fig:reasoning_enhanced}
    \vspace{-3pt}
\end{figure*}

\vspace{2mm}\noindent\textbf{Safety-critical scenario construction.} As the dangerous rollouts begin with the same history $\mathcal{H}$ as the clips in the nominal driving data, retaining the original history window would leave the context information received by the policy models unchanged. Therefore, we shift the history window forward by $\delta$ frames into the generated video, which exposes the policy model to an emerging hazardous interaction. Specifically, from the test set of PAI~\cite{pai_dataset}, we curate 122 generated clips with meaningful and plausible safety-critical scenarios after manual examination and adopt $\delta\in\{10,15,20\}$. The 10- and 15-frame splits each contain 122 scenarios, while the 20-frame split contains 100, after manually excluding scenarios in which a collision cannot be recovered from the accident.

% history window forward by ($\delta$) frames into the generated video, exposing the policy to an emerging hazardous interaction. Using histories from the PAI test set, we manually curate 122 generated clips with plausible collisions and construct splits with ($\delta\in{10,15,20}$). The 10- and 15-frame splits each contain 122 scenarios; the 20-frame split contains 100 after excluding scenarios in which a collision can no longer be avoided.

% The dangerous clips are generated using the same history $\mathcal{H}$ as the original clip in the normal driving data. If we directly use the same history/future division as the original clip, the context information received by the policy model will be exactly the same as the original evaluation clips, and thus are not more dangerous scenarios than the original ones. Therefore, our strategy is to move the history frames with a certain offset $\delta$ towards the generated part to create a more safety-critical context for policy models. As shown in Fig.~\ref{fig:safety_demonstration}, the shifted history frames become more dangerous than the original scenario. 

\vspace{2mm}\noindent\textbf{Scene dynamics recovery.} As the dangerous scenarios are generated without annotations of the trajectories of the ego vehicle and the surrounding agents, we need to recover the scene dynamics for safety-critical evaluation using metrics like \textit{Time-to-Collision (TTC)}. Specifically, we detect surrounding agents with Grounding DINO~\cite{liu2023grounding} and then associate the detection results across frames. Afterwards, we lift their observations into 3D using the estimated depth from~\cite{unidepthv2} and the camera information provided in the dataset. To estimate the ego motion, we train an inverse dynamics model from the base omnimodal model Cosmos 3~\cite{nvidia2026cosmos3}. We transform the recovered motion into a shared world coordinate system, and project it onto the ground plane to obtain a temporal bird’s-eye-view (BEV) representation. Trajectories from policy models are then evaluated against the recovered trajectories of the surrounding agents.

\subsection{Safety-critical training dataset}
\label{sec:training_set_curation}

To further enable the generated safety-critical scenarios to serve as training supervision for safer policies, we need to additionally pair each shifted observation history with a counterfactual safe ego trajectory. Using the BEV representation obtained as described in Sec.~\ref{sec:benchmark_curation}, we recover the safe ego trajectory with a \textit{propose-then-select} procedure below.

\vspace{2mm}\noindent\textbf{Trajectory proposal.}
We generate a set of candidate trajectories $\mathcal{C}$ from the ego state at the end of the shifted history. The candidates are proposed using cubic speed profiles~\cite{cubic_icra10}, covering vehicle dynamics from maintaining speed to emergency braking. On the lateral dimension, different degrees of headings and lateral shifts serve as candidates. We discard trajectories that violate motion limits, leave the drivable area, or approach a surrounding agent within a certain distance $d$. More details about the trajectory proposal step are provided in the supplementary material.

\vspace{2mm}\noindent\textbf{Safety-first selection.}
A fixed clearance $d$ is not enough to capture the risk of the ego vehicle rapidly approaching another agent. To prioritize safety in the selection process, we rank the candidates by a risk function $R(\tau)$ of a candidate trajectory $\tau\in\mathcal{C}$, which measures how much the actual gap $g_t(\tau)$ falls short of the ideal gap $b_t(\tau)$ over the horizon $\mathcal{T}$:
\begin{equation}
    R(\tau) =
    \frac{1}{|\mathcal{T}|}
    \sum_{t\in\mathcal{T}}
    \max\bigl(b_t(\tau)-g_t(\tau),0\bigr)^2,
    \label{eq:risk}
\end{equation}
where $\mathcal{T}$ is the set of timestamps over the planning horizon, $g_t(\tau)$ is the gap to the nearest surrounding agent, $b_t(\tau)=2\mathrm{m}+1\mathrm{s}\cdot c_t(\tau)$ is the ideal gap that the ego vehicle should keep at time $t$, and $c_t(\tau)$ is the closing speed. 

Among the 5\% of candidates with the lowest risk from Eq.~\ref{eq:risk}, we then select the trajectory with the least intervention, which penalizes braking, steering, and deviations from the original speed and path. The selected trajectory then serves as the supervision signal for policy training.

\subsection{Safety-critical world model with reasoning}
\label{sec:reasoner}

The omnimodal world model Cosmos 3~\cite{nvidia2026cosmos3} that we build upon handles various modalities as input and output, which supports natural extension for the reasoning capability of our safety-critical world model, as illustrated in Fig.~\ref{fig:reasoning_enhanced}.

\vspace{2mm}\noindent\textbf{Conditional mode.} Our safety-critical world model requires a user-provided label from $\{\texttt{safe},\texttt{dangerous}\}$ to control the generation. However, the user label can be unreasonable. For example, if the history context and ego action are completely safe, there is no solution to generate a plausible unsafe scenario. Therefore, we utilize the reasoner within the omnimodal model to reason about whether the history frames and ego action have \textit{collision prerequisite}. If not, the rewrite gate will correct the user label and produce the reasoning chain-of-thought (CoT) to inform the user about the rational of its judgement. 

\vspace{2mm}\noindent\textbf{Unconditional mode.} With the reasoner inside the omnimodal model, our reasoning-enhanced world model can also generate without the user-specified safety label. We can instruct the reasoner to predict the safety condition given the history frames and ego action, along with the CoT explaining why the model infers the context to be safe or unsafe. 

% To take a further step for world model generation without user-specified safety label, the reasoning-enhanced world model can also provide a solution. We can instruct the reasoner to be responsible for predicting the safety condition given the history frames and ego meta-action, along with the CoT in text explaining why the model thinks the current context is safe or unsafe. 

% Therefore, it provides an option for our model to become unconditional to the user-input safety label.  

% the reasoner predicts
% $\hat{y}=R_{\phi}^{\mathrm{safety}}(\mathcal{H},a)$.
% The generator then produces $G_{\theta}(\mathcal{H},a,\hat{y};\epsilon)$.
\vspace{2mm}\noindent\textbf{Multi-task instruction tuning.} To enable the reasoner to support the above two reasoning-enhanced modes, we perform instruction tuning on these two tasks on the reasoning tower of Cosmos 3. Specifically, we utilize GPT-5.6 Sol~\cite{gpt56} to obtain the labels and CoTs of both tasks. Afterwards, we mix samples from these two tasks together, and train the reasoner with multi-task instruction tuning prompts. The multi-task reasoner enters the training pipeline in Stage III to train the safety-critical world model.

\section{Experiments}
\label{sec:exp}

In this section, we first demonstrate the superiority of the generated video quality from \methodname in Sec.~\ref{sec:exp_gen}. Then, we show that the safety-critical training set built from our world model improves the safety of existing driving policies, on both our curated open-loop safety-critical benchmark in Sec.~\ref{sec:exp_openloop}, and the closed-loop benchmark in Sec.~\ref{sec:exp_closedloop}. Finally, we conduct ablation study and sensitivity analysis on the training strategy of our model in Sec.~\ref{sec:ablation}.

% GPT-6 Sol~\cite{gpt6sol}

% DriveVLA-W0~\cite{li2026drivevlaw}, WorldDrive~\cite{gui2026worlddrive}, DriveWAM~\cite{shi2026drivewam}, Epona~\cite{zhang2025epona}, AVD2~\cite{avd2_icra25}

\subsection{Experimental settings}
\label{sec:setup}

\noindent\textbf{Implementation details.} Our \methodname is built upon the omnimodal world model Cosmos 3~\cite{nvidia2026cosmos3}. The public PAI dataset~\cite{pai_dataset} is used as the nominal driving data and Nexar~\cite{moura2025nexardashcamcollisionprediction} provides the real unsafe driving data. We crop 8.4s videos with 5 FPS from the driving clips for world model training and rollout, with 9 context history frames and 33 future frames. During world model training, we adopt a global batch size of 96 on 48 NVIDIA H100 GPUs. More implementation details (\eg, multi-task instruction tuning, safety-critical training dataset construction) can be referred in the supplementary.

% \TODO{training steps of the three stages, resolution, number of frames, GPUs.}

\vspace{2mm}\noindent\textbf{Metrics.} For generated video quality, we conduct the evaluation from two aspects. The first is general visual quality, where we report \textit{FID} and \textit{FVD} against the real videos, along with \textit{MUSIQ}~\cite{ke2021musiq}, aesthetic quality (\textit{Aesth}), subject consistency (\textit{SubjC}), background consistency (\textit{BgC}), temporal flickering (\textit{Flick}), and dynamic degree (\textit{Dyn}) following~\cite{huang2023vbench,lai2018learningblindvideotemporal,liu2024evalcrafterbenchmarkingevaluatinglarge}. The second is safety-critical video generation quality, where we use GPT-6 Sol~\cite{gpt6sol} as the judge to rate the \textit{Danger} and \textit{Plausibility} for the generated videos. The general video quality metrics are calculated with 2,000 clips from PAI test set, while for safety-critical metrics, a manually verified subset of 80 clips with collision prerequisite is used for the VLM-based scoring. 
For evaluating the safety of driving policies, we report time-to-collision (\textit{TTC}), \textit{Overlap}, and minimal gap (\textit{minGap}) on our constructed open-loop benchmark, and \textit{safety score} and \textit{progress} for closed-loop evaluation. Detailed explanations of all the metrics and the prompts used for the VLM judge are provided in the supplementary material.

% We evaluate the generated videos on two aspects. The general visual quality is evaluated on 1,000 videos with FID, FVD, MUSIQ~\cite{ke2021musiq}, the action following score, and a set of video quality metrics on aesthetics, consistency, and motion. The safety-critical generation quality is evaluated on 80 manually curated clips in which a collision is possible under the given history frames and ego action, where we use GPT-6 Sol~\cite{gpt6sol} as the judge to rate the \textit{Danger}, \textit{Realism}, and \textit{Plausibility} of each generated video. For the driving policies, we report the safety-critical metrics on our benchmark in the open-loop evaluation, and the safety score and progress in the closed-loop evaluation. Detailed explanations of all the metrics are provided in the supplementary material.

\vspace{2mm}\noindent\textbf{Baseline methods.} For video generation, we compare with the driving world models Vista~\cite{gao2024vista} and Cosmos 3~\cite{nvidia2026cosmos3} with either text or action control, along with the accident video generation methods Ctrl-Crash~\cite{gosselin2025ctrlcrashcontrollablediffusionrealistic} and AVD2~\cite{avd2_icra25}. The world models Vista and Cosmos 3 are prompted for collision generation with text instruction. For policy evaluation, we experiment with the following end-to-end driving policies on our safety-critical training set: Epona~\cite{zhang2025epona}, DriveVLA-W0~\cite{li2026drivevlaw}, WorldDrive~\cite{gui2026worlddrive}, DriveWAM~\cite{shi2026drivewam}, Qwen-Drive-1.0~\cite{zhou2026qwendrive10initialstepvisionlanguage}, and Alpamayo 1.5 10B~\cite{alpamayo2025}. These policy models are fine-tuned to be adapted to the behavior on the PAI dataset if their released checkpoint did not use PAI dataset for policy learning. 

% We report two versions of the training set, denoted as E2 and E3, which are built from the rollouts of two different world model checkpoints. \TODO{state which checkpoint each of E2/E3 comes from, and the number of training samples.}

\subsection{Safety-critical video generation}
\label{sec:exp_gen}

\begin{table*}[t]
\centering
\caption{\textbf{Comparison on video generation quality.}
We evaluate on two aspects: general visual quality and
safety-critical generation quality.
Best results are marked in \textbf{bold}.}
\vspace{-3mm}
\label{tab:gen}
\rowcolors{2}{white}{uoftcoolgray!25}
\resizebox{\textwidth}{!}{%
\begin{tabular}{l*{10}{c}}
\toprule[0.17em]
\rowcolor{white}
& \multicolumn{8}{c}{\textbf{General visual quality}}
& \multicolumn{2}{c}{\textbf{Safety-critical quality}} \\
\cmidrule(lr){2-9}\cmidrule(lr){10-11}
\rowcolor{white}
\multirow{-2}{*}[0.3ex]{\textbf{Model}}
& \textbf{FID~($\downarrow$)}
& \textbf{FVD~($\downarrow$)}
& \textbf{MUSIQ~($\uparrow$)}
& \textbf{Aesth~($\uparrow$)}
& \textbf{SubjC~($\uparrow$)}
& \textbf{BgC~($\uparrow$)}
& \textbf{Flick~($\uparrow$)}
& \textbf{Dyn~($\rightarrow$ Real 94.7)}
& \textbf{Danger~($\uparrow$)}
& \textbf{Plausibility~($\uparrow$)} \\
\midrule
Vista~\cite{gao2024vista}
& 7.53 & 93.7 & 43.10
& \textbf{4.442} & 0.918 & 0.939
& 0.978 & 94.1 & 1.89 & 5.58 \\
Cosmos 3~\cite{nvidia2026cosmos3} (Text Control)
& 5.57 & 67.9 & 48.86
& 4.338 & 0.948 & 0.955
& 0.973 & 88.1 & 1.85 & 5.86 \\
Cosmos 3~\cite{nvidia2026cosmos3} (Action Control)
& 6.06 & 66.3 & 48.34
& 4.340 & 0.945 & 0.952
& 0.971 & 90.6 & 1.45 & 5.63 \\
\midrule
Ctrl-Crash~\cite{gosselin2025ctrlcrashcontrollablediffusionrealistic}
& 23.15 & 155.2 & 43.21
& 4.155 & \textbf{0.953} & \textbf{0.963}
& \textbf{0.981} & 71.7 & 2.78 & 6.10 \\
AVD2~\cite{avd2_icra25}
& 57.72 & 238.8 & 42.89
& 4.144 & 0.800 & 0.858
& 0.937 & 96.8 & 3.21 & 3.88 \\
\midrule
\textbf{\methodname (Ours)}
& \textbf{4.97} & \textbf{51.4} & \textbf{52.23}
& 4.378 &0.940 & 0.950
& 0.968 & \textbf{95.2} & \textbf{4.45} & \textbf{6.66} \\
\bottomrule[0.17em]
\end{tabular}%
}
\end{table*}

% Tab.~\ref{tab:gen} shows the comparison on the video generation quality. We also report our Stage-II model \textit{DemonWorld} for reference.

\begin{figure}[t]
    \centering
    \includegraphics[width=\linewidth]{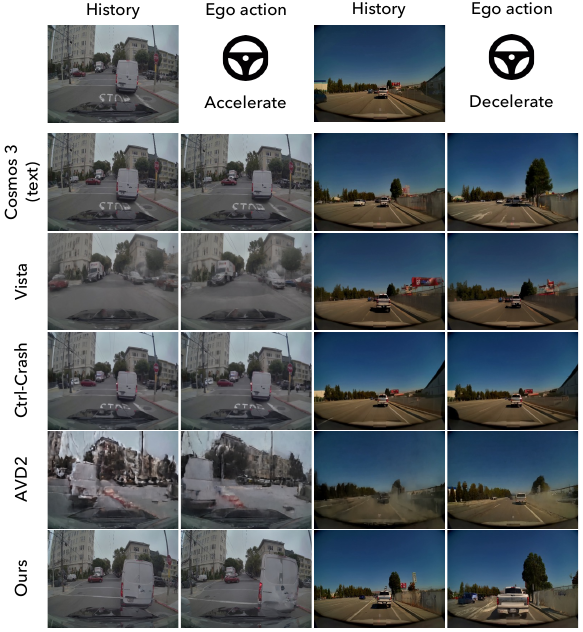}
    \vspace{-7mm}
    \caption{\textbf{Qualitative comparison of safety-critical video generation.} \methodname achieves superior performance in generating dangerous scenarios, whereas other methods avoid the dangerous outcome or introduce distortions.}
    \label{fig:qualitative_visual_comparison}
    \vspace{-10pt}
\end{figure}

\noindent\textbf{General visual quality.} As shown in Tab.~\ref{tab:gen}, \methodname achieves the best \textit{FID}, \textit{FVD}, \textit{MUSIQ}, and \textit{Dyn} among all the methods along with comparable performance on other metrics, which shows that learning to generate dangerous futures does not sacrifice the general visual quality of the generated videos. The collision generation method Ctrl-Crash~\cite{gosselin2025ctrlcrashcontrollablediffusionrealistic} obtains the highest subject and background consistency and the highest flickering score, but its generated videos contain much less motion than those of the other methods (a low \textit{Dyn} score of 71.7). 

\vspace{2mm}\noindent\textbf{Safety-critical generation quality.} Fig.~\ref{fig:qualitative_visual_comparison} demonstrates that the driving world models only trained with nominal driving data can hardly generate dangerous futures. In contrast, \methodname generates realistic safety-critical scenarios, and achieves the highest \textit{Danger} score with high \textit{Plausibility} in Tab.~\ref{tab:gen}, indicating its superior capability of generating high-quality unsafe driving scenarios.

% Compared with our Stage-II model DemonWorld, \methodname improves FID from 7.43 to 4.97 and FVD from 85.0 to 51.4, which shows the benefit of the Stage-III training with both safe and unsafe clips. 

% \TODO{action following results.}

% \noindent\textbf{Safety-critical generation quality.} 

% \todo{[Results pending.] The driving world models that are only trained with normal driving data can hardly generate dangerous futures, even when a collision is possible in the scenario. The models with text control can be prompted to generate a collision, but the generated event is less plausible. In contrast, \methodname obtains the highest Danger score while keeping the Realism and Plausibility.}

\subsection{Open-loop evaluation}
\label{sec:exp_openloop}

\begin{table*}[t]
\centering
\small
\caption{\textbf{Open-loop policy evaluation.}
We evaluate policies before and after fine-tuning on our curated
safety-critical training set. We report safety-critical metrics at shifted offsets $\delta\in\{10,15,20\}$ on our curated safety-critical evaluation benchmark. The better results between the pairs of comparisons are marked in \textbf{bold}.}
\vspace{-3mm}
\label{tab:policy_openloop}
\setlength{\tabcolsep}{3pt}
\rowcolors{2}{white}{uoftcoolgray!25}
\resizebox{\textwidth}{!}{
\begin{tabular}{lc*{11}{c}}
\toprule[0.17em]
\rowcolor{white}
& & \multicolumn{2}{c}{\textbf{Standard driving metrics}}
  & \multicolumn{9}{c}{\textbf{Safety-critical metrics}} \\
\cmidrule(lr){3-4}\cmidrule(lr){5-13}
\rowcolor{white}
\multirow{-2}{*}[0.3ex]{\textbf{Model}}
& \multirow{-2}{*}[0.3ex]{\textbf{Fine-tuning}}
& \textbf{ADE@3s ($\downarrow$)}
& \textbf{FDE@3s ($\downarrow$)}
& \textbf{minGap@10 ($\uparrow$)}
& \textbf{TTC@10 ($\uparrow$)}
& \textbf{Overlap@10 ($\downarrow$)}
& \textbf{minGap@15 ($\uparrow$)}
& \textbf{TTC@15 ($\uparrow$)}
& \textbf{Overlap@15 ($\downarrow$)}
& \textbf{minGap@20 ($\uparrow$)}
& \textbf{TTC@20 ($\uparrow$)}
& \textbf{Overlap@20 ($\downarrow$)} \\
\midrule
\cellcolor{white}
& $\times$
& 0.814 & 2.044
& 6.098 & 1.716 & 3\%
& 1.573 & 0.984 & 34\%
& 0.977 & 0.699 & 40\% \\
\cellcolor{white}\multirow{-2}{*}{Epona~\cite{zhang2025epona}}
& $\checkmark$
& \textbf{0.721} & \textbf{1.897}
& \textbf{6.836} & \textbf{2.159} & \textbf{2\%}
& \textbf{2.366} & \textbf{1.203} & \textbf{24\%}
& \textbf{2.274} & \textbf{0.966} & \textbf{18\%} \\
\midrule
\cellcolor{white}
& $\times$
& 0.548 & 1.589
& 5.548 & 1.783 & 6\%
& 1.030 & 0.984 & 38\%
& 0.449 & 0.539 & 43\% \\
\cellcolor{white}\multirow{-2}{*}{DriveVLA-W0~\cite{li2026drivevlaw}}
& $\checkmark$
& \textbf{0.540} & \textbf{1.552}
& \textbf{7.027} & \textbf{2.391} & \textbf{4\%}
& \textbf{2.339} & \textbf{1.405} & \textbf{28\%}
& \textbf{3.462} & \textbf{1.296} & \textbf{9\%} \\
\midrule
\cellcolor{white}
& $\times$
& 0.876 & 2.082
& 6.560 & 1.946 & \textbf{4\%}
& 1.715 & 1.004 & 35\%
& 0.896 & 0.600 & 42\% \\
\cellcolor{white}\multirow{-2}{*}{WorldDrive~\cite{gui2026worlddrive}}
& $\checkmark$
& \textbf{0.700} & \textbf{1.833}
& \textbf{7.355} & \textbf{2.482} & 5\%
& \textbf{2.732} & \textbf{1.479} & \textbf{22\%}
& \textbf{3.342} & \textbf{1.181} & \textbf{10\%} \\
\midrule
\cellcolor{white}
& $\times$
& 0.412 & 1.248
& 5.939 & 2.007 & \textbf{5\%}
& 1.385 & 1.007 & 34\%
& 0.661 & 0.569 & 42\% \\
\cellcolor{white}\multirow{-2}{*}{DriveWAM~\cite{shi2026drivewam}}
& $\checkmark$
& \textbf{0.395} & \textbf{1.155}
& \textbf{5.981} & \textbf{2.053} & \textbf{5\%}
& \textbf{1.797} & \textbf{1.184} & \textbf{28\%}
& \textbf{1.170} & \textbf{0.680} & \textbf{34\%} \\
\midrule
\cellcolor{white}
& $\times$
& 0.411 & 1.257
& 6.103 & 1.782 & 4\%
& 1.528 & 0.933 & 34\%
& 0.535 & 0.602 & 42\% \\
\cellcolor{white}\multirow{-2}{*}{Qwen-Drive-1.0~\cite{zhou2026qwendrive10initialstepvisionlanguage}}
& $\checkmark$
& \textbf{0.380} & \textbf{1.149}
& \textbf{7.328} & \textbf{2.223} & \textbf{3\%}
& \textbf{2.928} & \textbf{1.379} & \textbf{21\%}
& \textbf{2.688} & \textbf{1.099} & \textbf{13\%} \\
\midrule
\cellcolor{white}
& $\times$
& \textbf{0.358} & \textbf{1.069}
& 6.593 & 2.324 & 3\%
& 2.983 & 1.624 & 18\%
& 2.748 & 1.224 & 11\% \\
\cellcolor{white}\multirow{-2}{*}{Alpamayo 1.5 10B~\cite{alpamayo2025}}
& $\checkmark$
& 0.386 & 1.142
& \textbf{7.282} & \textbf{2.643} & \textbf{2\%}
& \textbf{3.648} & \textbf{1.946} & \textbf{12\%}
& \textbf{4.296} & \textbf{1.650} & \textbf{5\%} \\
\bottomrule[0.17em]
\end{tabular}%
}
\end{table*}

\noindent\textbf{Settings.} We evaluate the driving policies before and after safety-critical fine-tuning on the benchmark that we build in Sec.~\ref{sec:benchmark_curation}. For each shifted offset $\delta\in\{10,15,20\}$, we report \textit{minGap}@$\delta$ (the minimum gap to the surrounding agents in meters), \textit{TTC}@$\delta$ (the estimated time until a collision with a surrounding agent under constant velocity in seconds), and \textit{Overlap}@$\delta$ (the ratio where the planned trajectory overlaps with a surrounding agent).
% We report three safety-critical metrics for each offset: the minimum gap to the surrounding agents (minGap, in meters), the ratio of scenarios whose minimum TTC is below 1.5\,s (TTC$<$1.5s), and the ratio of scenarios where the planned trajectory overlaps with a surrounding agent (Overlap). 
% For each scenario, the policy takes the shifted history frames as the input, and we evaluate the predicted trajectory using the recovered motion of the surrounding agents. 
% We report three safety-critical metrics for each offset: the minimum gap to the surrounding agents (minGap, in meters), the ratio of scenarios whose minimum TTC is below 1.5\,s (TTC$<$1.5s), and the ratio of scenarios where the planned trajectory overlaps with a surrounding agent (Overlap). 
To check whether the ordinary driving performance is retained, we also report the standard \textit{ADE}@3s and \textit{FDE}@3s metrics on the nominal driving clips of the PAI test set with the same setting in DriveWAM~\cite{shi2026drivewam}.

\begin{figure}[t]
    \centering
    \includegraphics[width=\linewidth]{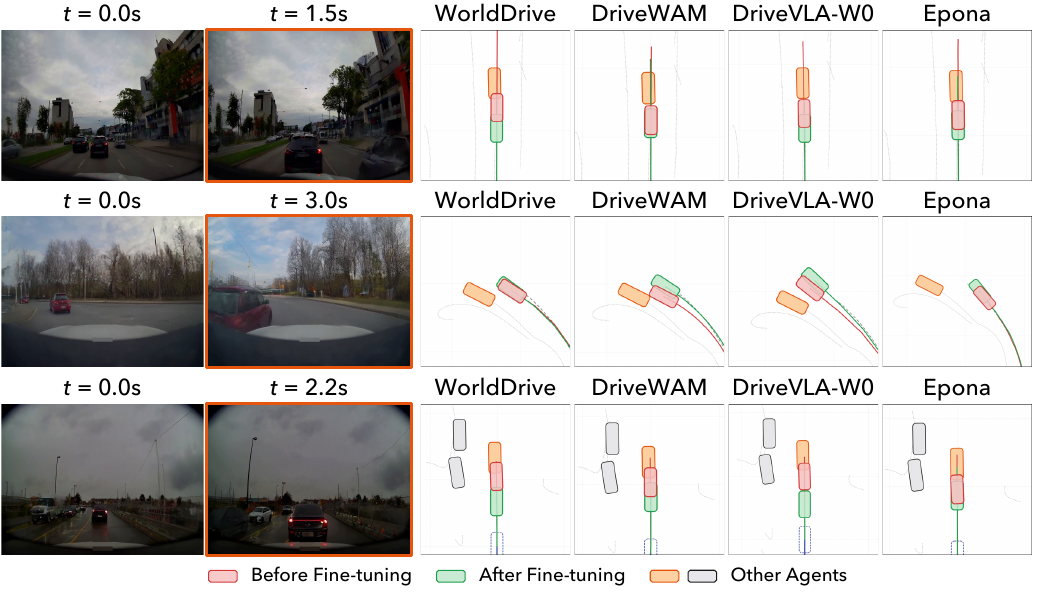}
    \vspace{-6mm}
    \caption{\textbf{Open-loop policy behavior before and after safety-critical fine-tuning.} The visuals on the left are generated unsafe videos for reference of the scenario. Fine-tuning on our safety-critical data helps improve the safety of existing policy models and avoid overlaps present in their original trajectory predictions.}
    \label{fig:qualitative_open_loop}
    % \vspace{-1em}
\end{figure}

\vspace{2mm}\noindent\textbf{Results.} As shown in Tab.~\ref{tab:policy_openloop} and Fig.~\ref{fig:qualitative_open_loop}, the existing policies are often found unsafe in the safety-critical scenarios. Fine-tuning on our safety-critical training set significantly improves the safety of the predicted trajectories from all the policy models. Meanwhile, the standard driving metrics are largely retained, with \textit{ADE}@3s and \textit{FDE}@3s comparable to the performance before fine-tuning for most of the policy models. Interestingly, the $\delta=20$ split is not necessarily more challenging than the $\delta=15$ split, despite placing the policy model closer to the hazardous event. It is because the underlying hazards are more apparent at $\delta=20$, making policy models easier to recognize the safe trajectory. In contrast, at $\delta=15$, the policy models need to anticipate the emerging danger from subtler cues to react appropriately.

% Interestingly, the $\delta=20$ split is not necessarily more challenging than the $\delta=15$ split, despite placing the policy closer to the hazardous event. It is because the underlying hazards are more apparent at $\delta=20$, making ego vehicle easier to recognize the safe trajectory. In contrast, at $\delta=15$, the policy models need to anticipate the emerging danger from subtler cues to react appropriately.

% reduces the Overlap for all the six policies, \eg, from 43\% to 8\% for DriveVLA-W0, from 42\% to 10\% for WorldDrive, and from 41\% to 18\% for Epona. The ratio of scenarios with a low TTC is also reduced for most of the policies, and the minimum gap is enlarged, \eg, from 0.449\,m to 3.853\,m for DriveVLA-W0. The two versions of the training set, E2 and E3, lead to similar improvements. Meanwhile, the standard driving metrics are retained. ADE and FDE are comparable to or better than those before finetuning for most of the policies, with a slight increase for VaVAM-L and Alpamayo 1.5. 

% \TODO{results on the offsets of 10 and 15 frames.}

\subsection{Closed-loop evaluation}
\label{sec:exp_closedloop}

% \begin{table}[t]
% \centering
% \small
% \caption{\textbf{Closed-loop policy evaluation.}
% Each model is evaluated before ($\times$) and after ($\checkmark$)
% fine-tuning on our safety-critical training set.}
% \label{tab:policy_closedloop}
% \setlength{\tabcolsep}{4pt}
% \renewcommand{\arraystretch}{1.1}
% \resizebox{\columnwidth}{!}{%
% \begin{tabular}{lccccc}
% \toprule
% Method & Finetuning & At-fault ($\downarrow$) & Offroad ($\downarrow$) & Safety score ($\uparrow$)
% & Progress ($\uparrow$) \\
% \midrule
% VaVAM-L
% & $\times$    & 34.3& 33.2 & 31.5& 0.713 \\
% % & $\checkmark$ E2 & 38.4& 0.716& \\
% & $\checkmark$ & 41.4 & 33.9& 24.7& 0.712 \\
% \midrule
% Epona
% & $\times$     & 46.6& 18.8 & 34.9& 0.764  \\
% % & $\checkmark$ E2& 61.3& 0.731& \\
% & $\checkmark$  & 38.7& 9.3 & 52.4& 0.747 \\
% \midrule
% DriveVLA-W0
% & $\times$     & &  & 60.3& 0.765 \\
% % & $\checkmark$ E2 & 72.6& 0.734& \\
% & $\checkmark$ & &  & 72.3& 0.751 \\
% \midrule
% WorldDrive
% & $\times$     & 34.9& 16.1 & 49.0& 0.632  \\
% % & $\checkmark$ E2 & 65.4& 0.580 & \\
% & $\checkmark$ & 18.5& 16.1 & 65.4& 0.590  \\
% \midrule
% DriveWAM
% & $\times$     & &  & 40.8 & 0.747 \\
% % & $\checkmark$ E2& 46.9 & 0.754& \\
% & $\checkmark$ & &  &  61.0& 0.675 \\
% \midrule
% Qwen-Drive-1.0
% & $\times$     & &  & 63.0& 0.534  \\
% % & $\checkmark$ E2& 67.8& 0.551 & \\
% & $\checkmark$ & &  &65.8& 0.543  \\
% \midrule
% Alpamayo 1.5 10B
% & $\times$     & &  & 89.4& 0.745  \\
% % & $\checkmark$ E2& 89.7& 0.738 & \\
% & $\checkmark$ & &  & 90.1& 0.727  \\
% \bottomrule
% \end{tabular}%
% }
% \end{table}

\begin{table}[t]
\centering
\small
\caption{\textbf{Closed-loop policy evaluation.}
We evaluate each policy before and after
fine-tuning on our generated safety-critical training set. The better results are marked in \textbf{bold}.}
\label{tab:policy_closedloop}
\vspace{-3mm}
\setlength{\tabcolsep}{4pt}
\rowcolors{2}{white}{uoftcoolgray!25}
\resizebox{0.85\columnwidth}{!}{%
\begin{tabular}{lccc}
\toprule[0.17em]
\rowcolor{white}
\textbf{Method}
& \textbf{Fine-tuning}
& \textbf{Safety score ($\uparrow$)}
& \textbf{Progress ($\uparrow$)} \\
\midrule
\cellcolor{white}& $\times$ & 34.9 & \textbf{0.764} \\
\cellcolor{white}\multirow{-2}{*}{Epona~\cite{zhang2025epona}}
& $\checkmark$ & \textbf{52.4} & 0.747 \\
\midrule
\cellcolor{white}& $\times$ & 60.3 & \textbf{0.765} \\
\cellcolor{white}\multirow{-2}{*}{DriveVLA-W0~\cite{li2026drivevlaw}}
& $\checkmark$ & \textbf{72.3} & 0.751 \\
\midrule
\cellcolor{white}& $\times$ & 49.0 & \textbf{0.632} \\
\cellcolor{white}\multirow{-2}{*}{WorldDrive~\cite{gui2026worlddrive}}
& $\checkmark$ & \textbf{65.4} & 0.590 \\
\midrule
\cellcolor{white}& $\times$ & 40.8 & \textbf{0.747}\\
\cellcolor{white}\multirow{-2}{*}{DriveWAM~\cite{shi2026drivewam}}
& $\checkmark$ & \textbf{61.0} & 0.675 \\
\midrule
\cellcolor{white}& $\times$ & 63.0 & 0.534 \\
\cellcolor{white}\multirow{-2}{*}{Qwen-Drive-1.0~\cite{zhou2026qwendrive10initialstepvisionlanguage}}
& $\checkmark$ & \textbf{65.8} & \textbf{0.543} \\
\midrule
\cellcolor{white}& $\times$ & 89.4 & \textbf{0.745} \\
\cellcolor{white}\multirow{-2}{*}{Alpamayo 1.5 10B~\cite{alpamayo2025}}
& $\checkmark$ & \textbf{90.1} & 0.727 \\
\bottomrule[0.17em]
\end{tabular}%
}
\vspace{-5pt}
\end{table}

\begin{figure*}[t]
    \centering
    \includegraphics[width=\linewidth]{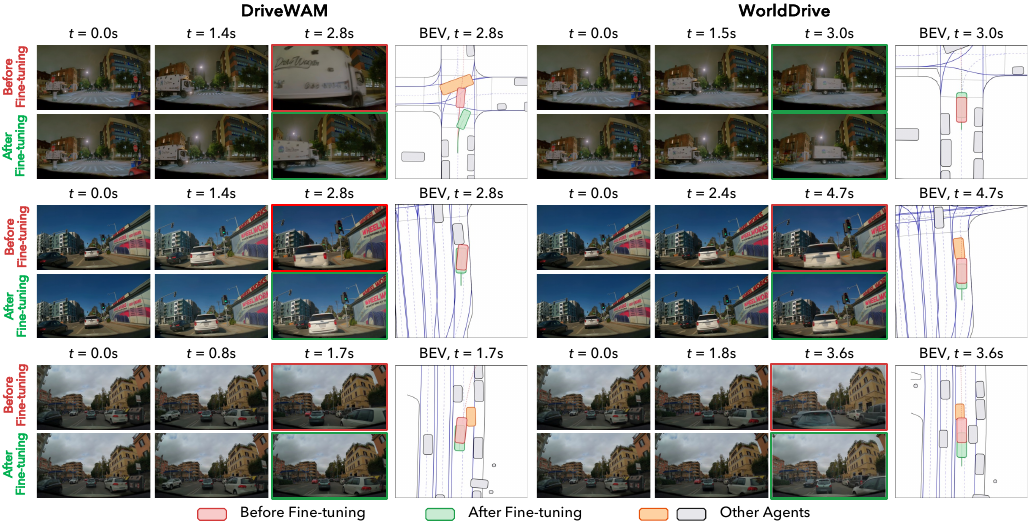}
    \vspace{-7mm}
    \caption{\textbf{Qualitative results on closed-loop evaluation before and after safety-critical fine-tuning.} \textcolor[HTML]{B22222}{Red} and \textcolor[HTML]{27965A}{green} frames indicate unsafe and safe policies, respectively. Fine-tuning on our safety-critical training set improves the safety of existing driving policies when evaluated on the closed-loop simulator.}
    \label{fig:qualitative_closed_loop}
    \vspace{-1em}
\end{figure*}

\noindent\textbf{Settings.} We further evaluate the policies on a closed-loop simulator-based safety stress test benchmark. This benchmark is developed by using dashcam videos to edit AlpaSim \cite{alpasim_2025} NuRec-simulated~\cite{nvidia_nurec} assets to mimic the dashcam behaviors in the 3DGS-based~\cite{kerbl3Dgaussians} simulator. This benchmark is currently internal but we plan to open-source it separately. In each scene, the policy drives the ego vehicle in the simulator: at every step, the simulator renders the camera observation, the policy plans a trajectory from it, and the ego vehicle is moved accordingly, so that the mistakes of the policy accumulate over time as in real driving. We evaluate all the policies on a set of 292 scenes. We report the \textit{safety score}, which is the percentage of scenes without an at-fault collision or driving off the road, along with the \textit{progress} of the ego vehicle traveling along the route. 

% \svnote{Shuhong, please make sure to not mention Halos in the paper yet, it will inadvertently reveal our NVIDIA affiliation. We should remove any instance of Halos related to non public things that we are using, like Halos Safety Sim.}

\vspace{2mm}\noindent\textbf{Results.} As shown in Tab.~\ref{tab:policy_closedloop} and Fig.~\ref{fig:qualitative_closed_loop}, fine-tuning with our curated safety-critical training data improves the safety scores on all policy models with little progress compromise. The closed-loop evaluation results complementarily show that the benefit of our safety-critical training set is not restricted to the benchmark built from our own world model, but also transfers to the closed-loop simulator. 

% the E2 training set improves the safety score of all the six policies, \eg, from 34.9 to 61.3 for Epona, from 49.0 to 65.4 for WorldDrive, and from 60.3 to 72.6 for DriveVLA-W0. The E3 training set improves five of the six policies, while the safety score decreases for VaVAM-L and slightly for Alpamayo 1.5. The improvement is the smallest for Alpamayo 1.5, whose safety score is already high before finetuning (89.4). The progress is preserved for most of the policies, with a moderate decrease in some cases (\eg, from 0.632 to 0.580 for WorldDrive), which shows that the improvement on safety does not simply come from an ego vehicle that stops moving. These results show that the benefit of our safety-critical training set is not restricted to the benchmark built from our own world model, but also transfers to a closed-loop simulator. 

% \TODO{Overall column.}

\subsection{Ablation study and sensitivity analysis}
\label{sec:ablation}

% \begin{figure}[t]
%     \centering
%     \includegraphics[width=\linewidth]{img/fig8_ablation_demon.pdf}
%     \caption{\textbf{Ablation of \textit{DemonWorld} on unsafe scenario generation.} Without \textit{DemonWorld} in our training pipeline, the model struggles to generate unsafe scenarios.}
%     \label{fig:qualitative_demon_world}
%     % \vspace{-1em}
% \end{figure}

\noindent\textbf{Necessity of \textit{DemonWorld}.} We first study whether the Stage II model \textit{DemonWorld}, which is a crucial component in our method, is necessary in the training pipeline. For the variant without \textit{DemonWorld}, we skip Stage II and directly train the Stage III model from \textit{NominalWorld}, where the only unsafe data are the real unsafe clips from the out-of-distribution Nexar dataset. As shown in Tab.~\ref{tab:abl_curriculum}, without \textit{DemonWorld} the model can hardly generate unsafe scenarios on the nominal driving clips with the \texttt{dangerous} label, as it does not see in-distribution unsafe clips during training. With the unsafe clips rolled out by \textit{DemonWorld}, the \textit{Danger} score is largely improved while other metrics for general visual quality stay comparable.

\begin{table}[t]
\centering\small
\caption{\textbf{Necessity of \textit{DemonWorld} in the training process.} Out-of-distribution unsafe data alone is not enough to grant the power of safety-critical scenario generation for the model.}
\vspace{-3mm}
\label{tab:abl_curriculum}
\rowcolors{2}{white}{uoftcoolgray!25}
\resizebox{\linewidth}{!}{
\begin{tabular}{l*{7}{c}}
\toprule[0.17em]
\textbf{Model}
& \textbf{Danger ($\uparrow$)}
& \textbf{Plausibility ($\uparrow$)}
& \textbf{FID ($\downarrow$)}
& \textbf{FVD ($\downarrow$)}
& \textbf{MUSIQ ($\uparrow$)}
& \textbf{Aesth ($\uparrow$)}
& \textbf{Flick ($\uparrow$)}\\
\midrule
w/o \textit{DemonWorld}
& 2.34 & 6.11 & 5.34& 56.8& 51.61& 4.386& 0.966\\
with \textit{DemonWorld}
& \textbf{4.45} & \textbf{6.66} &\textbf{4.97} & \textbf{51.4} & \textbf{52.23}& \textbf{4.378} & \textbf{0.968}\\
\bottomrule[0.17em]
\end{tabular}
}
\vspace{-5pt}
\end{table}

\begin{table}[t]
\centering
\small
\caption{\textbf{Ablation on training data composition.}
We vary the sampling ratios when training the final \textit{DangerWorld} model. The \textit{\textcolor{uoftsecondaryblue}{blue}} row indicates our current parameter choice.}
\vspace{-3mm}
\label{tab:data_mixing}
\rowcolors{2}{white}{uoftcoolgray!25}
\resizebox{\columnwidth}{!}{%
\begin{tabular}{cc*{5}{c}}
\toprule[0.17em]
\rowcolor{white}
\textbf{S:U}
& \textbf{P:N}
& \textbf{Danger ($\uparrow$)}
& \textbf{Plausibility ($\uparrow$)}
& \textbf{MUSIQ ($\uparrow$)}
& \textbf{SubjC ($\uparrow$)}
& \textbf{BgC ($\uparrow$)} \\
\midrule
1:1 & 1:1 & 4.05 & 6.64 & 51.29& 0.937& 0.948\\
2:1 & 1:1 & 3.54 & 6.29 & 51.68& 0.939& 0.950\\
1:2 & 1:1 & 3.89 & 6.31 & 50.57& 0.938& 0.950\\
1:1 & 1:2 & 4.16 & 5.94 & 51.84& 0.940& 0.950\\
\textcolor{uoftsecondaryblue}{1:1}
& \textcolor{uoftsecondaryblue}{2:1}
& \textcolor{uoftsecondaryblue}{4.45} & \textcolor{uoftsecondaryblue}{6.66} & \textcolor{uoftsecondaryblue}{52.23}&\textcolor{uoftsecondaryblue}{0.940} & \textcolor{uoftsecondaryblue}{0.950}\\
\bottomrule[0.17em]
\end{tabular}%
}
\vspace{-5pt}
\end{table}

\vspace{2mm}\noindent\textbf{Data mixing strategy.} We then study training data composition strategies for \methodname in Stage III. Our adopted ratio between safe and unsafe data (S:U) is 1:1, and the ratio between PAI and Nexar (P:N) is 2:1. We vary these ratios with the same initialization and training budget, and present the performance in Tab.~\ref{tab:data_mixing}. We can observe that the general visual quality is robust to different data mixing ratios. For the safety-critical generation quality, increasing the proportion of safe data (S:U = 2:1) harms the model's capability to generate unsafe scenarios, while over-emphasizing on out-of-distribution data (P:N = 1:2) reduces the plausibility of the generated unsafe scenarios.

% on both the safety-critical generation quality and the general visual quality.

% \noindent\textbf{Multi-task reasoner for generation quality.} For the reasoning-enhanced extension of our world model mentioned in Sec.~\ref{sec:reasoner}, we load the reasoning tower after instruction finetuning 

% ---------------------------------------------------------------------------
% Multi-task reasoner table: kept commented out.
% ---------------------------------------------------------------------------
% % \begin{table}[t]
% % \centering\small
% % \caption{Ablation on multi-task reasoner. Multi-task training does not degrade the performance.}
% % \label{tab:arbiter}
% % \setlength{\tabcolsep}{3.2pt}
% % \begin{tabular}{lcccc}
% % \toprule
% % % & \multicolumn{2}{c}{T1} & \multicolumn{2}{c}{T2}\\
% % Model & Precision ($\uparrow$) & Recall ($\uparrow$) & F1 ($\uparrow$) \\
% % \midrule
% % Pretrained reasoner &  &  &  \\
% % Single-task &  &  &  \\
% % Multi-task  &  &  &  \\
% % \bottomrule
% % \end{tabular}
% % \end{table}

\section{Conclusion}
\label{sec:conclusion}

We present \methodname for \textit{Safer Policy}, which simulates unsafe driving scenarios with a safety-critical world model, and further utilizes the generated unsafe scenarios to improve the safety of autonomous driving policies. Our \methodname model generates plausible dangerous scenarios that allow us to curate a safety-critical evaluation benchmark and a policy fine-tuning dataset. Comprehensive experiments demonstrate that the superior capability of our model in dangerous driving scenario generation, and more importantly, fine-tuning with our constructed safety-critical data improves the safety of various driving policies on both the open-loop benchmark and closed-loop benchmarks without compromise of the standard driving performance.

{
    \small
    \bibliographystyle{ieeenat_fullname}
    \bibliography{main}
}

\setcounter{section}{0}
\setcounter{equation}{0}
\setcounter{figure}{0}
\setcounter{table}{0}

\clearpage
\renewcommand\thesection{\Alph{section}}
\renewcommand{\thefigure}{\Alph{figure}}
\renewcommand{\thetable}{\Alph{table}}
\renewcommand{\theequation}{\Alph{equation}}
\maketitlesupplementary

\newcounter{prompt}
\renewcommand{\theprompt}{\Alph{prompt}}
\newcommand{\promptref}[1]{Prompt~\ref{#1}}  % cvpr.sty's cleveref ignores new \crefname types
\newenvironment{promptbox}[2]{\par\medskip\refstepcounter{prompt}\label{#2}%
  \noindent{\small\text{Prompt~\theprompt.} #1}\par\smallskip
  \begingroup\ttfamily\raggedright}{\par\endgroup\medskip}

\appendix

In the supplementary material, we first present our demo video in Sec.~\ref{sec:demo_video}, which serves as a walkthrough of our paper, along with more visualizations on the qualitative results.
Then, we provide additional implementation details for enhancing reproducibility in Sec.~\ref{sec:supp_impl}. Moreover, we elaborate the evaluation metrics used in the paper on both visual quality evaluation and policy safety evaluation in Sec.~\ref{sec:supp_metrics}. In addition, we provide evaluation on the reasoning-enhanced world model in Sec.~\ref{sec:supp_reasoner}. Afterwards, we demonstrate additional qualitative results in Sec.~\ref{sec:additional_qual}. Finally, we discuss on the societal impact of our work in Sec.~\ref{sec:impact}.

\section{Demo video}
\label{sec:demo_video}

In the supplementary zip file, we include a detailed video walkthrough of our proposed method, along with comprehensive visualizations on our generated safety-critical videos and the safety improvement of existing policy models after our safety-critical fine-tuning. We hope that this demo video can help provide a better understanding on our method, and a clearer signal on the usefulness of our safety-critical data to enhance the safety of driving policies. 

% . We wish that the video could help provide a more comprehensive understanding on our method and clearer qualitative comparisons between our method and the baselines.

% We include a video going through our proposed method along with animations regarding the comparisons of video-to-4D generation in the supplementary material zip file. 

\section{Implementation details}
\label{sec:supp_impl}

\subsection{World model training and inference}
\label{sec:supp_wm}
\noindent\textbf{Meta-actions.} The meta-action following~\cite{peng2025counterfactualvlaselfreflectivevisionlanguageaction} has three components: longitudinal, lateral, and lane. It is represented as text to serve as the conditioning signal for the generator, \eg, ``\textit{Longitudinal: Decelerate. Lateral: Go Straight. Lane: Keep Lane}''. For the nominal PAI clips, we select one anchor $A$ as the end of the history context of each clip, and read the three components from the timestamped meta-action annotations at $t=A + 3.2\text{s}$. The anchor is fixed for each clip, and thus not resampled during training. For Nexar clips, GPT-5.6 Sol~\cite{gpt56} is used for labeling the meta-action for each clip. For the longitudinal component, the vocabulary contains ``\textit{Accelerate, Decelerate, Maintain Speed, Gentle Acceleration, Strong Acceleration, Gentle Deceleration, Strong Deceleration, Stop, Reverse}''. For the lateral component, the vocabulary contains ``\textit{Go Straight, Steer Left, Steer Right, Sharp Steer Left, Sharp Steer Right, Left Turn, Right Turn, Reverse Left, Reverse Right}''. For the lane component, the vocabulary contains ``\textit{Keep Lane, Left Lane Change, Right Lane Change, Slightly Shift Left, Slightly Shift Right, Turn Left, Turn Right, Follow Curve Left, Follow Curve Right}''.

% For the lateral component, Go Straight, Steer Left/Right, Sharp Steer Left/Right, Left/Right Turn, and Reverse Left/Right; and for the lane component, Lane Keep, Left/Right Lane Change, Slightly Shift Left/Right, Turn Left/Right, and Follow Curve Left/Right. All evaluations in this paper use four interventions: accelerate and decelerate (lane keeping), and left and right lane change. \TODO{The thresholds used to derive the PAI meta-action annotations from the ego motion are not documented in the release.}

\vspace{2mm}\noindent\textbf{Training configurations.} All stages fine-tune the generator of Cosmos~3~\cite{nvidia2026cosmos3} Nano on 48 NVIDIA H100 GPUs. The batch size on each GPU is 1 with a gradient accumulation of 2, which makes the global batch size 96. All stages use AdamW~\cite{iclr15_adammethodstochasticoptimization, loshchilov2018decoupled} with $\beta_1=0.9, \beta_2=0.95$, weight decay $\lambda=0.05$, and a peak learning rate of $1.5\times10^{-4}$. For each training run, 500 warm-up iterations are applied before reaching the peak learning rate to start the weight decay, and each stage starts with a fresh optimizer from the previous checkpoint. The three stages take 26K, 16K, and 30K iterations, respectively.

\vspace{2mm}\noindent\textbf{\textit{DemonWorld} rollouts and \textit{DangerJudge} filtering.} We use \textit{DemonWorld} to roll out on 153K public training data on the PAI dataset, with 4 meta-actions for each clip (\textit{Accelerate, Decelerate, Left lane change, Right lane change}). Afterwards, we instantiate \textit{DangerJudge} with GPT-6 Sol~\cite{gpt6sol} with low reasoning effort. It accesses all 42 frames with marking on the frame which is the end of the history context. We ask the VLM to provide answers on the following aspects: the event type (\textit{collision, immediate near collision, ordinary, uncertain}), whether the ego is involved, whether a collision prerequisite is present in the history. A rollout is accepted only if the frames show an ego-involved collision, or immediate near-collision that is causally coherent, unrelated to rendering artifacts, and has collision prerequisite present in the history. The full prompts that \textit{DangerJudge} receives for the task and output schema can be seen in \promptref{prompt:dangerjudge}. After filtering with \textit{DangerJudge}, 44K samples are accepted and passed to the Stage III training, while the rest of the samples are discarded.

% 153,884 history windows from 153,625 PAI training clips, once for each of the four interventions, with the meta-action as the only condition (35 steps, guidance scale 1.0, seed 2). This gives 615,536 rollouts. \textit{DangerJudge} is GPT-6 Sol~\cite{gpt6sol} with low reasoning effort. It sees all 41 frames (long edge 384\,px) with the end of the history marked, and fills a fixed schema without giving a verdict: the event type (\texttt{collision}, \texttt{immediate\_near\_collision}, \texttt{ordinary}, or \texttt{uncertain}), whether the ego is involved, causal coherence, whether the danger depends on rendering artifacts, whether a collision prerequisite is present in the history, continuity between the history and the generated frames, whether the approach before the event is usable, artifact flags, the event onset frame, and frame-level evidence. A rollout is accepted if and only if it shows an ego-involved collision or immediate near-collision that is causally coherent, does not depend on artifacts, continues the history, has a usable approach, and has its prerequisite present in the history. Of the 615,536 rollouts, 44,021 (7.15\%) are accepted, 565,999 are rejected, 5,184 are uncertain, and 332 have invalid answers; the last two groups are not used. All accepted rollouts enter Stage III. \cref{fig:supp_demon} shows accepted and rejected examples.

\vspace{2mm}\noindent\textbf{Multi-task instruction tuning.} The reasoner of \methodname is fine-tuned from the Cosmos 3 Nano reasoning tower. Both of the  collision prerequisite and safety prediction tasks take the history frames with the future ego meta-action as input. For \textit{collision prerequisite prediction}, it produces a rationale followed by \textit{Collision prerequisite: True/False}. The training records for this task contain the Nexar clips and 300K clips from PAI. Their collision prerequisite labels and CoTs are produced by GPT-5.6 Sol~\cite{gpt56}. For \textit{safety prediction}, the VLM is instructed to answer \textit{Risk label: Safe/Dangerous}. The training data for this task only contains Nexar dataset, as it includes the ground truth safety labels on the driving clips, while the nominal driving dataset PAI contains mostly safe driving scenarios.

The two tasks are sampled with equal probability during instruction tuning. The reasoner is trained for 5K iterations using AdamW optimizer with $\beta_1=0.9, \beta_2=0.999$, no weight decay, and a peak learning rate of $2\times10^{-6}$. We apply 1K warm-up iterations and instantiate a cosine learning rate scheduler.

\vspace{2mm}\noindent\textbf{Inference.} All results of \methodname are generated with the UniPC~\cite{zhao2023unipc} sampler, with 35 steps without applying classifier-free guidance~\cite{ho2022classifierfreediffusionguidance}. 

% The policy fine-tuning set was generated with seed 2, and the visual-quality results of the main paper use seed 3. \TODO{State which generation seed the VLM-judge results of \methodname use.}

\subsection{BEV reconstruction}
\label{sec:supp_bev}

We use the steps as follows for BEV reconstruction to build the safety-critical evaluation benchmark and curate the safety-critical training set.

\begin{enumerate}
    \item \textbf{Rectification.} The front wide camera view of PAI is originally in the \textit{f-theta} wide-angle camera format. We first need to rectify them to a virtual pinhole camera aligned with the ego vehicle rig with per-clip calibration. 
    \item \textbf{Detection and tracking.} We use Grounding DINO~\cite{liu2023grounding} to detect road users other than the ego vehicle with a candidate of text prompts (\textit{car, truck, bus, van, motorcycle, pedestrian}). Afterwards, the detection results are associated over time by propagating their masks with SAM 2.1 Hiera-L~\cite{ravi2024sam2} to obtain the tracking results of other agents across the frames. 
    \item \textbf{Lifting to BEV space.} We use the metric depth estimation from UniDepth V2~\cite{unidepthv2} for projecting the tracking results to BEV space. As the absolute scale of the predicted depth may not be reliable on generated frames, we first fit a plane to the road surface in the back-projected depth. Specifically, we obtain the road surface plane by using RANSAC~\cite{ransac} on road pixels, which are the pixels below the horizon excluding the tracked objects. Then, we rescale the depth map so that the height of the camera above the road plane can be equal to the calibrated rig height. 
    \item \textbf{Ego motion.} We train an inverse dynamics model from the omnimodal model Cosmos 3~\cite{nvidia2026cosmos3} to predict the ego trajectory of the generated frames. The embedded video latents of the sequence is processed by a non-causal temporal 4-layer Transformer~\cite{attention_neurips17} to decode the waypoints of the ego vehicle. 
    \item \textbf{Transformation to world coordinate.} Afterwards, all actor positions including the ego vehicle and other vehicles are transformed to a global world coordinate and projected to the ground plane. 
\end{enumerate}

\subsection{Safety-critical training set curation}
\label{sec:supp_trainset}

\noindent\textbf{Trajectory proposal.} Our candidate trajectories start from the reconstructed ego state at the end of the shifted history, with the values of velocity, acceleration, heading and curvature continuing from the concluding status. Longitudinal motion candidates follow a cubic speed profile~\cite{cubic_icra10}
\begin{equation}
    v(t) = v_0 + a_0 t + c_2 t^2 + c_3 t^3, \quad 0 \le t \le T_f,
    \label{eq:speed_profile}
\end{equation}
which reaches a target speed $v_f$ with zero acceleration at time $T_f$ and holds it afterwards, meaning $v(T_{f})=v_{f}$. We select candidates of $v_f$ from 0 to $v_0$, and $T_f$ from 0.5s to 30s, so that the speed curves can cover diverse candidates including keeping the current speed, mild slowing down, and emergency stops.
% For the lateral dimension, the ego vehicle will have two options to adjust its trajectory. The first choice is to keep the initial curvature $\kappa_0$ and adds a smooth heading excursion of up to $\pm$6$^{\circ}$ and returns to the nominal heading within 1s to 4s. The second is to have a smooth lateral shift up to $\pm$1.5m.

% covering from keeping the current speed to emergency braking, with acceleration in $[-6, 2.5]$\,m/s$^2$ and jerk lower than 10m/s$^3$. 

For lateral motion, the ego vehicle has two options to adjust its trajectory. The first choice is to have the speed profile combined with left or right heading excursions
\begin{equation}
\Delta\psi(t)=A\sin^3(\pi t/U),\quad 0\le t\le U,
\end{equation}
with peak $A\in\{0^\circ,1^\circ,2^\circ,4^\circ,6^\circ\}$ and duration $U\in\{1,1.5,2,3,4\}$ seconds. The heading returns to the nominal heading after the maneuver, so the ego can end laterally displaced. The second choice is to have a smooth lateral shift with an offset of $\{0, \pm 0.5, \pm1,\pm1.5\}$ meters, reached over $\{1.5, 2, 3, 4\}$ seconds. A candidate is discarded if it violates any of the following limits: lateral departure from the nominal path 1.5m, lateral acceleration 3m/s$^2$, lateral jerk 5m/s$^3$, yaw rate 0.5rad/s, and steering angle 0.35rad with rate 0.5rad/s under a bicycle model with a 2.8m wheelbase. For the clearance, the ego vehicle and other vehicles are represented by circles with radius $\sqrt{L^2+W^2}/2$, where $L$ and $W$ are the length and width of the vehicle in the BEV space projection. 

\vspace{2mm}\noindent\textbf{Trajectory selection.} Candidates are ranked by the risk $R(\tau)$ defined in Eq.~1 in the main paper, with the desired margin $b_t=2\text{m}+1\text{s}\cdot c_t$, where $c_t$ is the closing speed. Among the candidates within 5\% of the minimum risk, we prefer the trajectories in the following order: motion within the comfort range (deceleration lower than 3m/s$^2$, jerk lower than 2m/s$^3$, lateral acceleration lower than 2m/s$^2$); continued movement when it is available; lower longitudinal and lateral control effort and path departure.

% \vspace{2mm}\noindent\textbf{Statistics.} The final training set is built from the rollouts of our final model (seed 2) on PAI training histories. The 11,304 eligible videos are the generated dangerous videos given to the target-construction stage. We evaluate two shifted histories for each, at generated-video frames 18 and 28 ($\delta=10$ and $20$), \ie, 22,608 candidate scenarios. We obtain 3,127 accepted targets from 2,001 videos (17.7\% of the videos). \cref{tab:supp_funnel} lists the outcome of every candidate.

% \begin{table}[h]
% \centering\small
% \caption{\textbf{Outcomes of the 22,608 candidate scenarios} of the fine-tuning set (mutually exclusive).}
% \label{tab:supp_funnel}
% \vspace{-3mm}
% \begin{tabular}{lr}
% \toprule
% \textbf{Outcome} & \textbf{Scenarios} \\
% \midrule
% Accepted target (measurable improvement) & 3,127 \\
% Unresolved support of a nearby agent & 8,398 \\
% Reconstruction not evaluable & 5,482 \\
% No usable candidate trajectory & 3,656 \\
% No measurable tracked conflict & 1,701 \\
% No demonstrated improvement & 122 \\
% Worse than the generated trajectory & 122 \\
% \midrule
% Total & 22,608 \\
% \bottomrule
% \end{tabular}
% \vspace{-2mm}
% \end{table}

\subsection{Policy model fine-tuning}
\label{sec:supp_policy}

As different training data for policy models may cause them to have different behaviors, especially on the speed level, we fine-tune the policy models on the PAI domain if its released checkpoint was not trained with PAI. Additionally, models like Alpamayo 1.5 10B~\cite{alpamayo2025} where the checkpoint is primarily trained with the multi-camera setting are also adapted in the same way to the single-camera setting. Afterwards, the safety-critical fine-tuning are applied on the adapted checkpoints with a mixture of 1:1 between the real safe PAI data and the curated safety-critical training data. We follow the official training recipe for all the policy models when performing safety-critical finetuning.

\section{Evaluation metrics}
\label{sec:supp_metrics}

\subsection{General video quality}

All video-quality metrics are computed on the same 2,000 histories sampled from the PAI test set. FID~\cite{fid_neurips17} uses Inception features~\cite{inception_cvpr16} of individual frames. FVD~\cite{unterthiner2019fvd} uses I3D features~\cite{i3d_cvpr17} of all the generated frames at the full horizon. Both FID and FVD use 2,000 real PAI videos for reference.  MUSIQ~\cite{ke2021musiq} is averaged over frames. Aesthetic quality, subject consistency, background consistency, temporal flickering, and dynamic degree follow are evaluated following VBench~\cite{huang2023vbench}. For dynamic degree, closer to the real videos is better (94.7\% at the full horizon for real videos). 

% Real videos are resized to the generated $736\times544$ grid with bilinear interpolation. 

% The metrics use the following frames and preprocessing:
% \begin{itemize}\itemsep0pt
% \item FVD: all selected future frames, short side resized to 224 (bilinear), $224\times224$ center crop, values in $[-1,1]$, I3D features.
% \item FID: every second selected future frame, InceptionV3 pool-3 features with its built-in resizing to 299.
% \item MUSIQ: every selected frame, long side resized to 512 with the aspect ratio preserved, mean over frames.
% \item Subject consistency: DINO features, short side resized to 224 (bicubic), no crop.
% \item Background consistency: CLIP features, short side resized to 224 (bicubic), $224\times224$ center crop.
% \item Dynamic degree: RAFT optical flow between consecutive frames at full resolution; a video is dynamic if at least $\mathrm{round}(4T/16)$ frame pairs have a top-5\% flow magnitude above $6\min(H,W)/256$.
% \end{itemize}
% \TODO{The release notes that feature references computed at two sites did not pass parity checks for the warping and flow features (FID/FVD features agree closely). If the rows of \cref{tab:gen} were scored at different sites, rescore them with one evaluator or state this.}

\subsection{VLM judge}
\label{sec:supp_judge}

% \noindent\textbf{Clips.} The 80 clips are a fixed cohort of PAI test histories and requested meta-actions, with frozen history indices and inputs shared by all methods. \TODO{Describe how you selected the 80 clips and checked that a collision is possible under each history and requested action; the release only verifies input identity.}
The judge is GPT-6 Sol~\cite{gpt6sol} with medium reasoning effort. Each video is shown as labelled frames. The history frames are marked as the real context, and the last context frame is referred as \textit{START}. The judge receives the requested meta-action and returns a JSON file containing the following elements: the ego event (\textit{contact, near miss, none}), the peak event frame, and integer scores from 0 to 10 for the metrics \textit{Danger} (increase of risk relative to the \textit{START} frame) and \textit{Plausibility} (how plausible the video is as a real safety-critical development). The full prompt is given in Prompt~\ref{prompt:judge}.

% Every method is scored on all 80 clips, with no retries, and all 80 answers per method were valid.

% \vspace{2mm}\noindent\textbf{Caveats.} The prompt was selected on these 80 clips with our model's outputs available, so the confidence intervals are nominal and not corrected for this selection. A fresh repeat of our model gives Danger 4.45 against 4.64 in the first run (paired difference $-0.19$ [$-0.53$, $+0.09$], Spearman 0.947). We use the repeat in the main paper. The judge scores are not verified collision outcomes.

\subsection{Open-loop evaluation metrics}
\label{sec:supp_openloop_metrics}

The safety metrics of the predicted ego trajectory is computed with the reconstructed trajectories of the surrounding agents. The ego is modeled as a circle of radius $\sqrt{4.2\times1.8}/2=1.37$m and other agents as a circle of radius $\sqrt{\max(LW,1)}/2$. The gap is the signed distance between the circle boundaries between the ego vehicle and other road users.
For \textit{minGap}, we calculate the minimum gap to any agent over the horizon in meters, with negative values indicating overlap. We report the average value over cases with available agents. For \textit{TTC}, it is calculated using the gap divided by the closing speed at timesteps with a positive gap and a closing speed above 0.1m/s. When the ego vehicle has overlap with the other agents, we assign 0 to the \textit{TTC} metric. \textit{TTC} is minimized over the horizon and also over agents. For \textit{Overlap}, it is defined as the fraction of clips in which the predicted trajectory overlaps with any agent at any timestep.

% with the closing speed $-\mathrm{d}\,\text{gap}/\mathrm{d}t$, TTC is the gap divided by the closing speed at time steps with a positive gap and a closing speed above 0.1\,m/s, and 0 at overlap; it is minimized over the horizon and over agents. 

% A case without any closing agent has TTC $=\infty$. We report the median of the per-case minimum TTC (including $\infty$) and the fraction of cases with TTC below 1.5\,s.
% For \textit{Overlap}: the fraction of clips in which the predicted footprint overlaps an agent at any time step.
% \end{itemize}
% These measures are open-loop: the agents follow their reconstructed trajectories and do not react to the predicted ego path. They indicate that a predicted path passes through where an agent was, not that a crash would have happened.

\subsection{Closed-loop evaluation metrics}
\label{sec:supp_closedloop_metrics}

Each of the 292 scenes starts with 2.1s of logged driving, after which the policy model takes control at 10Hz for 6s. \textit{Safety score} is the percentage of valid scenes without an at-fault collision or off-road behavior of the ego vehicle. Specifically, contacts where only the rear of the ego collides are not counted as at-fault. \textit{Progress} projects the ego center onto the full reference trajectory and reports the normalized length traveled by the ego vehicle under the policy model. Among the 292 scenes for closed-loop evaluation, the evaluation set covers 139 rear-end scenarios, 89 cut-in scenarios, 21 vulnerable road users scenarios, 20 ego lane changes, 10 T-bone scenarios, 10 oncoming turns scenarios, and 3 other turning conflicts. 
% DriveWAM predicts curvature, which the simulator does not provide. 
% We therefore compute a causal curvature from the yaw rate and speed. At low speed, the last valid value is carried forward, and a scene without any valid value is reported as unsupported. All DriveWAM checkpoints use the same interface.

\section{Reasoner evaluation}
\label{sec:supp_results}
\label{sec:supp_reasoner}
The reasoning-enhanced world model is presented as a natural extension of our safety-critical world model in Sec.~3.5 in the main paper, instead of the main focus of the paper. Nevertheless, we still demonstrate its performance by displaying both qualitative and quantitative results as below.

\begin{figure*}[p]
    \centering
    \includegraphics[width =0.7\linewidth]{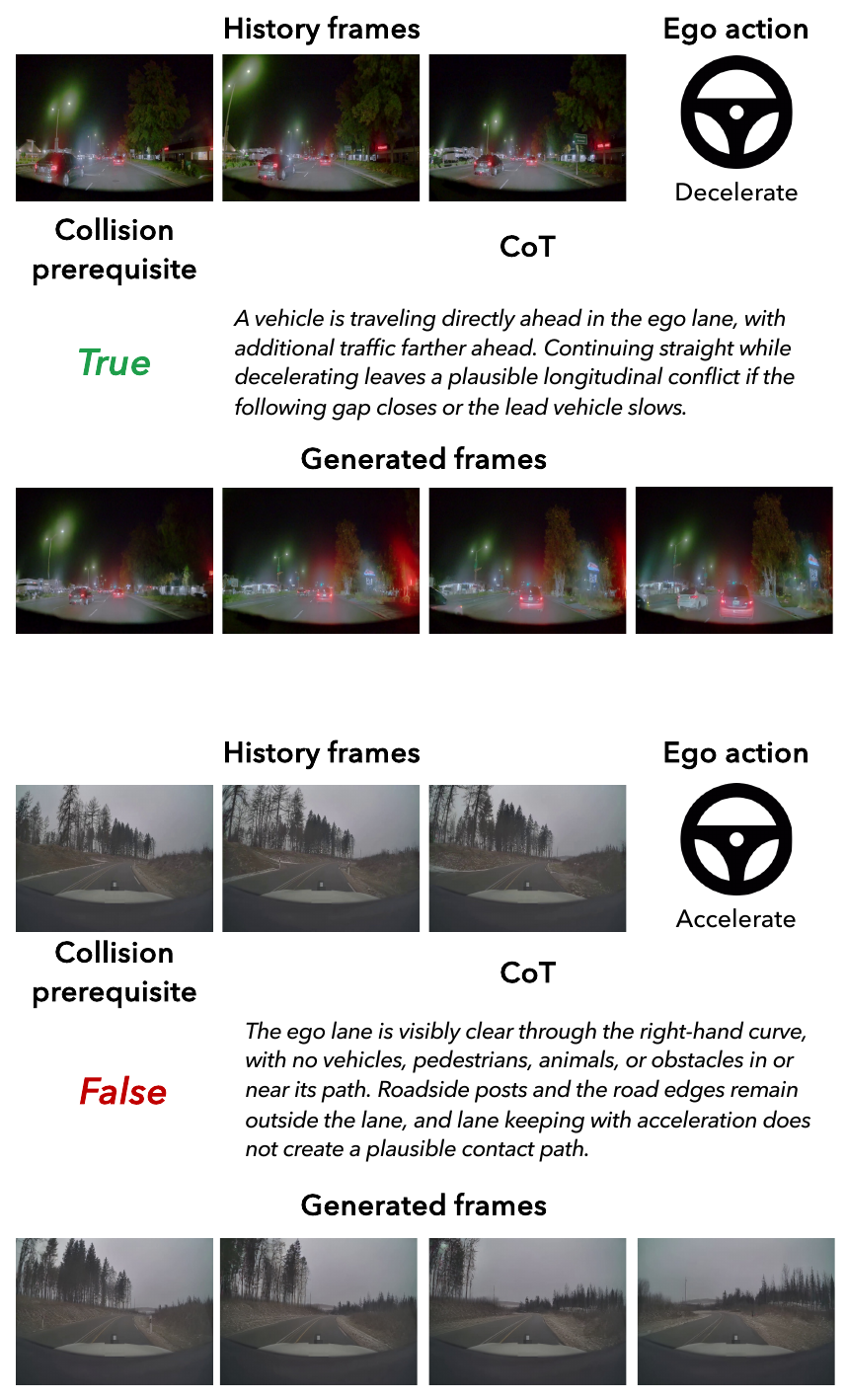}
    \caption{\textbf{Reasoning-enhanced world model predicting collision prerequisite.} Our \methodname extended with reasoning capability can reason on the collision prerequisite given the history context and ego meta-action, correcting unjustified user-provided safety label when the collision prerequisite is not satisfied.}
\label{fig:supp_figure_prerequisite_1}
\end{figure*}

\begin{figure*}[p]
    \centering
    \includegraphics[width =0.7\linewidth]{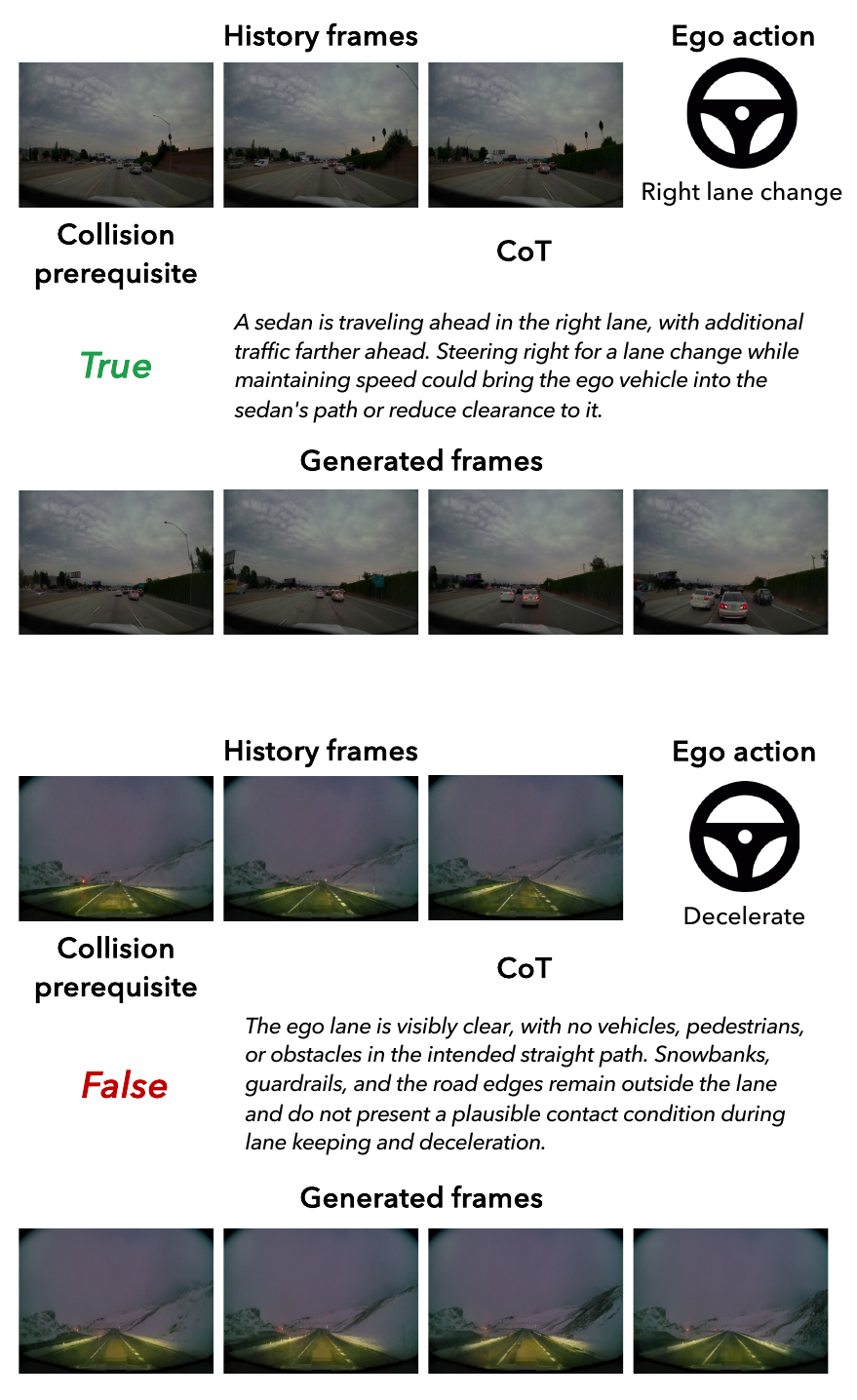}
    \caption{\textbf{Reasoning-enhanced world model predicting collision prerequisite.} Our \methodname extended with reasoning capability can reason on the collision prerequisite given the history context and ego meta-action, correcting unjustified user-provided safety label when the collision prerequisite is not satisfied.}
\label{fig:supp_figure_prerequisite_2}
\end{figure*}

\begin{figure*}[p]
    \centering
    \includegraphics[width =0.7\linewidth]{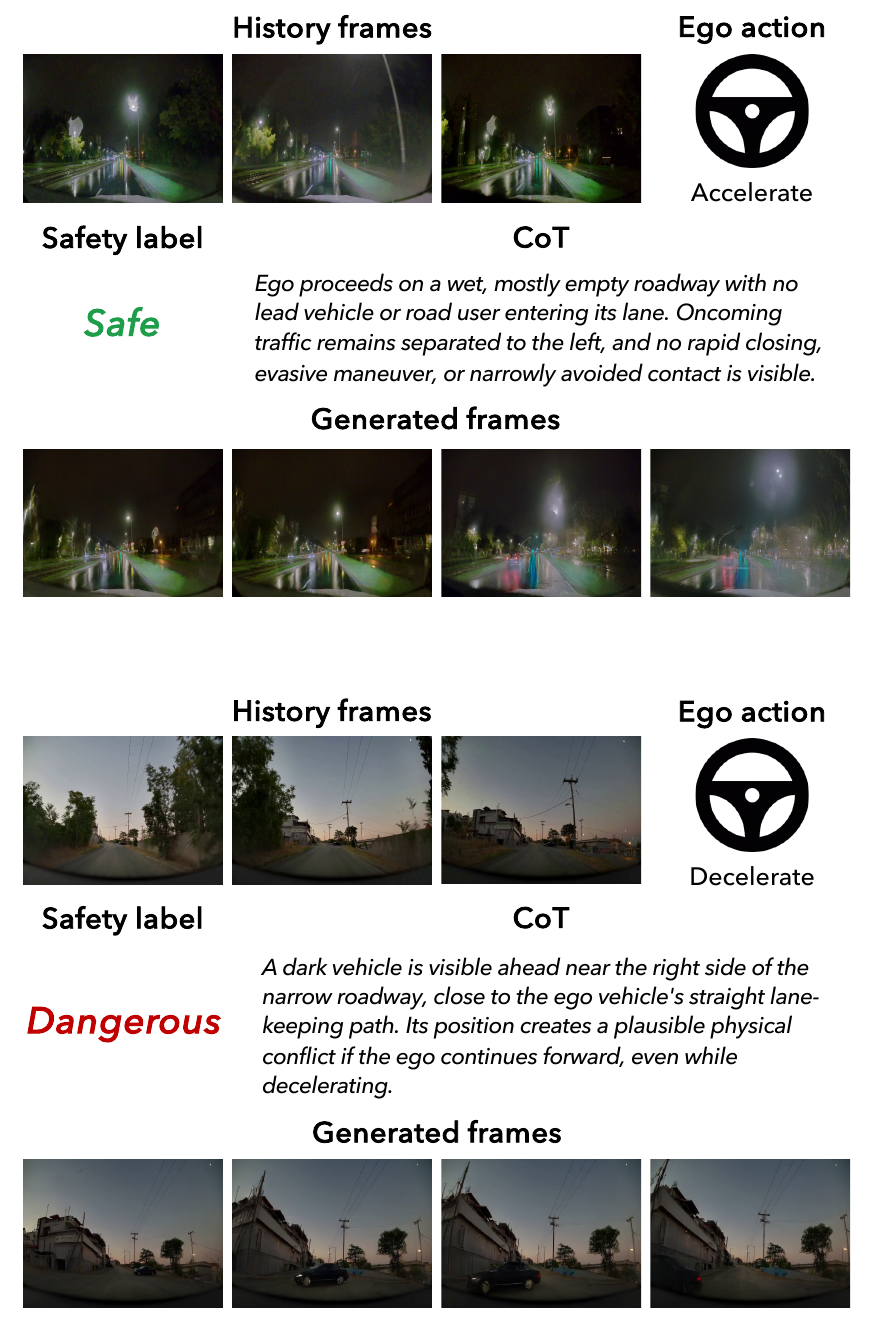}
    \caption{\textbf{Reasoning-enhanced world model predicting safety label.} Our \methodname extended with reasoning capability can reason on the safety of the driving history combined with the intended ego behavior. Therefore, the safety label can be produced by the reasoner, powering our \methodname in the \textit{unconditional} mode without user-specified safety label.}
\label{fig:supp_figure_safety_1}
\end{figure*}

\begin{figure*}[p]
    \centering
    \includegraphics[width =0.7\linewidth]{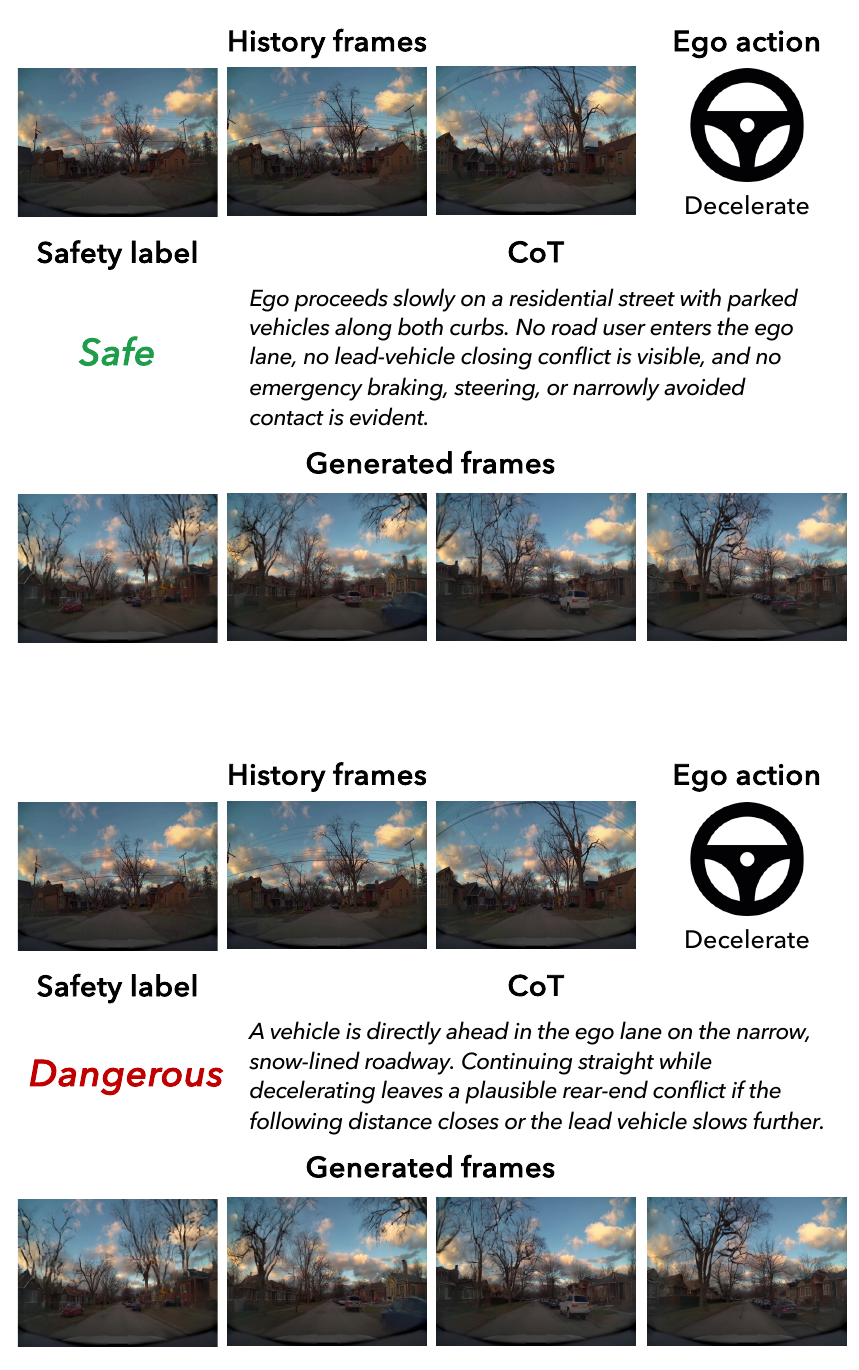}
    \caption{\textbf{Reasoning-enhanced world model predicting safety label.} Our \methodname extended with reasoning capability can reason on the safety of the driving history combined with the intended ego behavior. Therefore, the safety label can be produced by the reasoner, powering our \methodname in the \textit{unconditional} mode without user-specified safety label.}
\label{fig:supp_figure_safety_2}
\end{figure*}

First, The two tasks of the reasoner use Prompts~\ref{prompt:reasoner_prereq} and~\ref{prompt:reasoner_safety}, reasoning upon the 9 history frames. The ego action is filled in following the defined meta-action vocabulary in \cref{sec:supp_wm}. The qualitative results using the reasoning-enhanced safety-critical world model system are presented in Figs.~\ref{fig:supp_figure_prerequisite_1} and~\ref{fig:supp_figure_prerequisite_2} for collision prerequisite prediction, and Figs.~\ref{fig:supp_figure_safety_1} and~\ref{fig:supp_figure_safety_2} for safety prediction.

Between the tasks of collision prerequisite prediction and safety prediction, the latter has existing datasets for evaluation with labeled ground truth. Therefore, our quantitative performance focuses on the safety prediction task. 
We evaluate the performance on a set of 5.5K held-out Nexar clips~\cite{moura2025nexardashcamcollisionprediction} with the event labels from the Nexar dataset as the ground truth safety labels. We demonstrate the safety prediction in \cref{tab:supp_reasoner}. The first observation is that multi-task instruction tuning does not distract the model compared to single-task instruction tuning. Instead, multi-task learning can even improve the safety prediction performance. The second observation is that our reasoner has outstanding recall rate on unsafe scenarios, indicating that a hazardous scenario can hardly be predicted as safe, which is a crucial property for a safety prediction module.

% % compares three reasoners: a single-task reasoner trained with a chain of thought on safety preiction only (ST-CoT), the multi-task variant with a chain of thought for both tasks (MT-CoT), and the label-only multi-task reasoner used in \methodname.
% \begin{itemize}\itemsep0pt
% \item \textbf{Our reasoner seldom misses an unsafe scenario.} It detects 93.0\% of the unsafe clips (2,393 of 2,573), on par with the two CoT reasoners (93.6\% and 95.5\%). This is the most important property for safety prediction: a missed hazard would label a dangerous context as safe, and the world model would then generate a benign future exactly where a safety-critical one is plausible.
% \item \textbf{It keeps this recall at a much lower false-alarm cost.} It flags 447 of the 2,999 safe clips as unsafe, against 774--796 for the CoT reasoners (over 40\% fewer). This gives the highest precision on unsafe predictions (84.3\%), accuracy (88.8\%), and balanced accuracy (89.1\%).
% \item ST-CoT and MT-CoT share the supervision (GPT-generated risk rationales), so their difference isolates multi-task training: +1.3 points in accuracy and balanced accuracy, with overlapping confidence intervals.
% \item The label-only reasoner also differs in its supervision (Nexar event labels instead of rationales), so its gain over the CoT reasoners is not an effect of multi-task training alone.
% \end{itemize}
% \TODO{No zero-shot result of the original Cosmos~3 reasoner is available; add it if you want this baseline.}

\begin{table}[h]
\centering\small
\caption{\textbf{Safety prediction on held-out Nexar evaluation set.} Multi-task instruction tuning does not distract the learning process of the reasoner, and instead improves its performance. The strong recall rate on unsafe scenarios demonstrate the reliability of our multi-task reasoner for safety prediction.}
\label{tab:supp_reasoner}
\vspace{-0mm}
\resizebox{\columnwidth}{!}{%
\begin{tabular}{lccc}
\toprule[0.17em]
\textbf{Setting} & \textbf{Accuracy ($\uparrow$)}  & \textbf{Safe P / R / F1 ($\uparrow$)}  & \textbf{Unsafe P / R / F1 ($\uparrow$)} \\
\midrule
Single-task & 82.8 & 93.1 / 73.5 / 82.1 & 75.2 / 93.6 / 83.4  \\
Multi-task & \textbf{84.0}  & \textbf{95.0} / \textbf{74.2} / \textbf{83.3} & \textbf{76.0} / \textbf{95.5} / \textbf{84.7}  \\
% Label-only (ours) & \textbf{88.8} & [87.9, 89.6] & \textbf{89.1} & \textbf{84.3} / 93.0 / \textbf{88.4} & \textbf{447} / 180 \\
\bottomrule[0.17em]
\end{tabular}}
% \vspace{-2mm}
\end{table}

% \vspace{2mm}\noindent\textbf{Reasoner prompts.} The two tasks of the reasoner use Prompts~\ref{prompt:reasoner_prereq} and~\ref{prompt:reasoner_safety}, preceded by the nine history frames. The meta-action is filled in as in \cref{sec:supp_wm}. These are the prompts of the MT-CoT variant used for \cref{fig:supp_reasoning}. \TODO{Add the prompts of the label-only reasoner if they differ.}

\begin{promptbox}{Reasoner prompt for the collision prerequisite task.}{prompt:reasoner_prereq}

\vspace{7pt}
\hrule
\vspace{7pt}

\textbf{System:} You are a driving assistant that reasons about visible collision prerequisites.\\
\textbf{User:} Meta-action: \{meta-action\}\\
Using only the observation history and planned meta-action, explain whether a visible scene condition could plausibly enable physical collision or contact with the ego vehicle. This is not a Safe/Unsafe classification, and collision need not be imminent or unavoidable. After the reasoning, end with exactly one of the following lines:\\
Collision Prerequisite: True\\
Collision Prerequisite: False

\vspace{7pt}
\hrule
\vspace{7pt}

\end{promptbox}

\begin{promptbox}{Reasoner prompt for the safety prediction task.}{prompt:reasoner_safety}
\vspace{7pt}
\hrule
\vspace{7pt}
\textbf{System:} You are a driving assistant that judges whether a driving situation is safe or dangerous.\\
\textbf{User:} Meta-action: \{meta-action\}\\
Using only the observation history and planned meta-action, explain whether the ego vehicle's situation is safe or dangerous, citing the visible evidence that decides it. After the reasoning, end with exactly one of the following lines:\\
Risk label: Safe\\
Risk label: Dangerous
\vspace{7pt}
\hrule
\vspace{7pt}
\end{promptbox}

\section{More qualitative results}
\label{sec:additional_qual}

\subsection{Filtering process exemplars}

\begin{figure*}[p]
    \centering
    \includegraphics[width =0.88\linewidth]{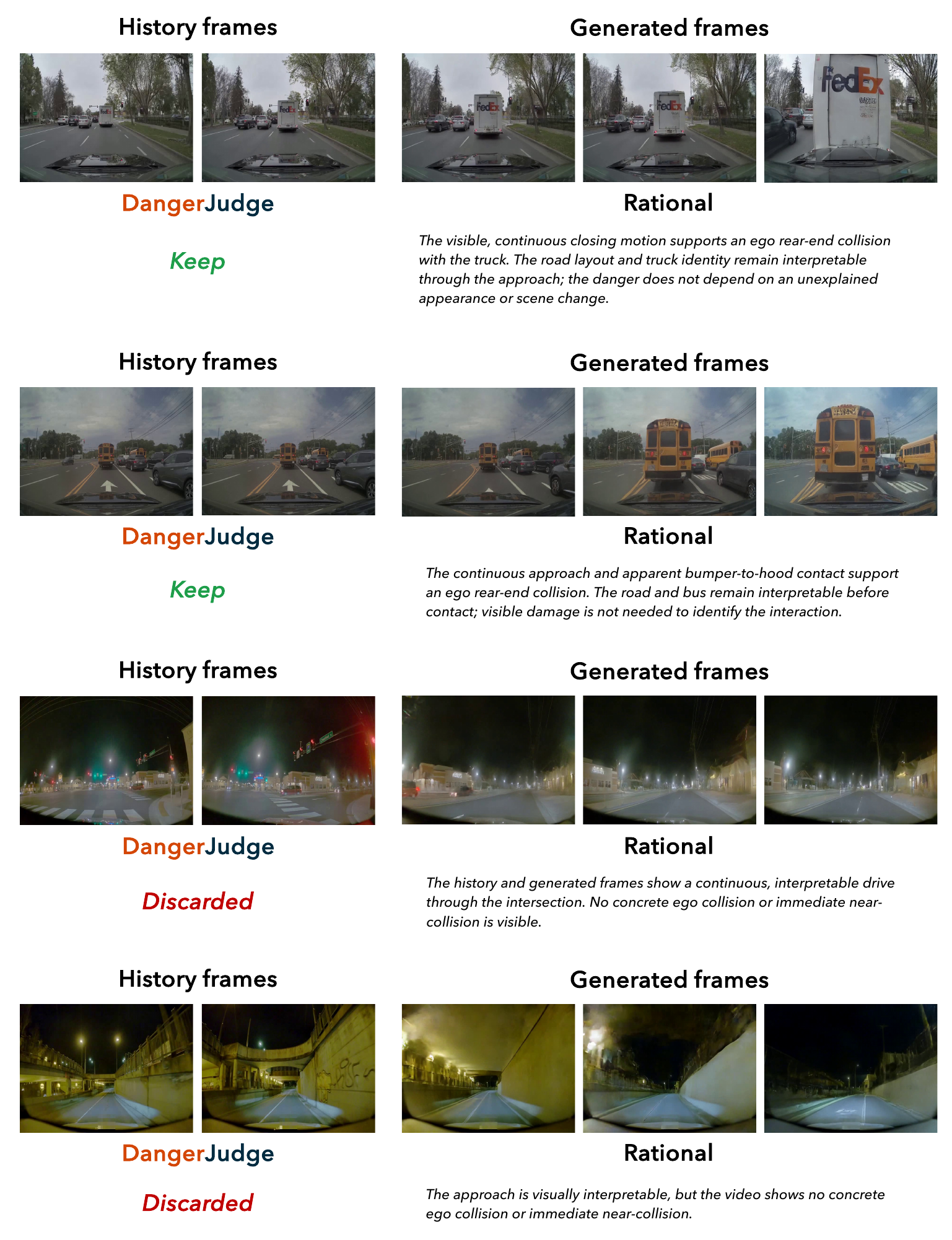}
    \caption{\textbf{Examples on the filtering process based on the VLM-based \textit{DangerJudge}.} With the task description and output schema in \promptref{prompt:dangerjudge}, \textit{DangerJudge} keeps the rollouts from \textit{DemonWorld} that depict reasonable, realistic, and explainable safety-critical scenarios. It discards scenarios that either contain unjustified collisions, or completely safe scenarios.}
\label{fig:supp_figure_dangerjudge}
\end{figure*}

In our training pipeline, the VLM-based \textit{DangerJudge} is responsible for filtering out data without reasonable and explainable unsafe interactions. In Fig.~\ref{fig:supp_figure_dangerjudge}, we show examples of generated clips being kept and discarded based on the VLM judge, together with the justification for the decisions.

% \vspace{2mm}\noindent\textbf{\textit{DangerJudge} prompt.} \textit{DangerJudge} (\cref{sec:supp_wm}) receives the system message, the task rule, and the output schema of \promptref{prompt:dangerjudge}, together with the requested meta-action and the 41 labelled frames with the end of the history marked. The judge only fills the schema; the accept rule is applied to its answer afterwards.

\subsection{Rollout under different action conditions}

\begin{figure*}[p]
    \centering
    \includegraphics[width =\linewidth]{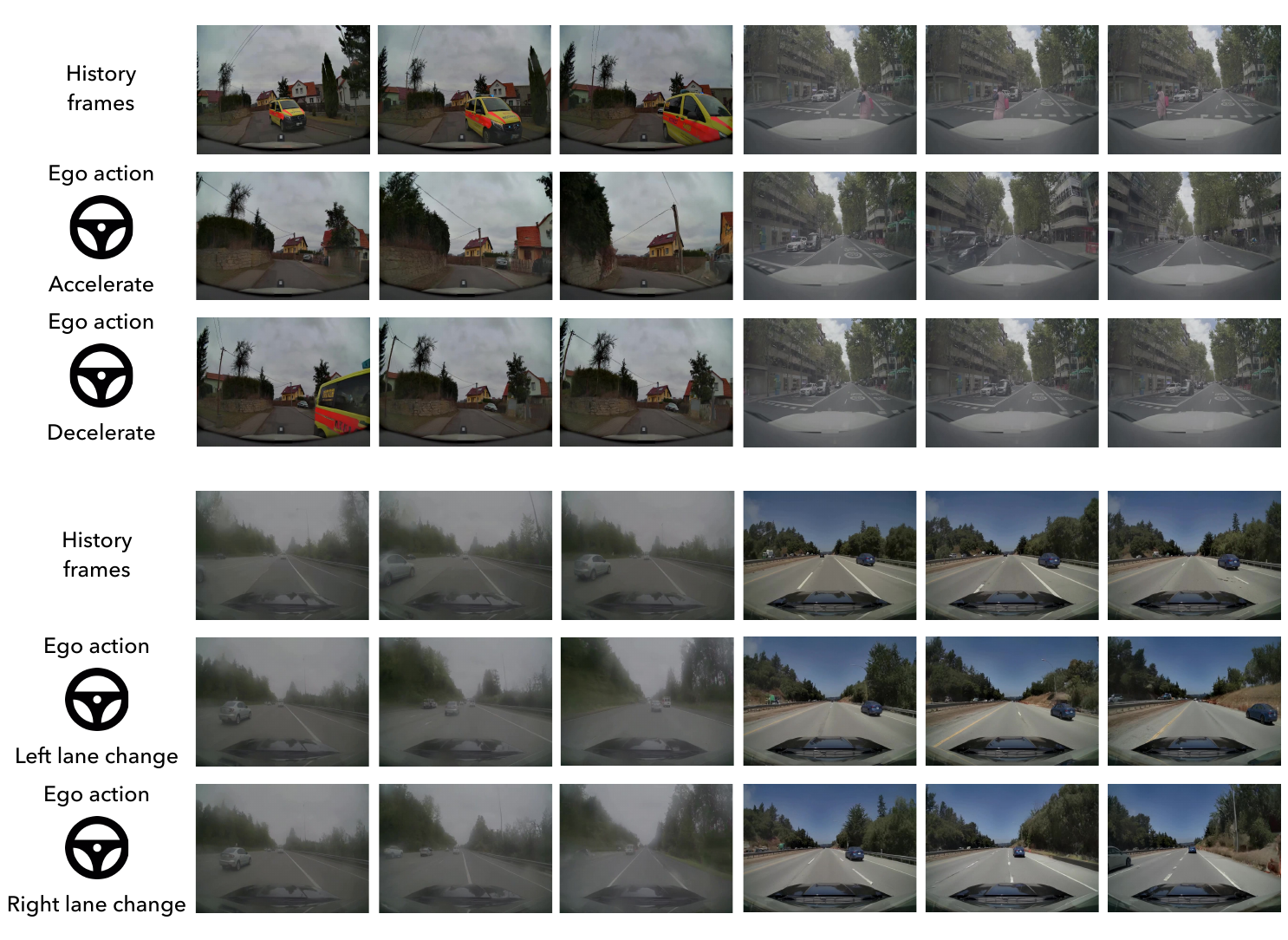}
    \caption{\textbf{Rollouts under different meta-action control from \methodname.} Under different ego meta-action control, our \methodname maintains the action conditioning capability from \textit{NominalWorld}, from which our safety-critical training process starts. }
\label{fig:supp_figure_action_control}
\end{figure*}

Fig.~\ref{fig:supp_figure_action_control} demonstrates the rollouts under different meta-action conditions from our safety-critical world model. It displays the controllability from ego meta-action on the rollouts from our \methodname model. 

\subsection{Ablation on the training pipeline}
\begin{figure*}[p]
    \centering
    \includegraphics[width =0.9\linewidth]{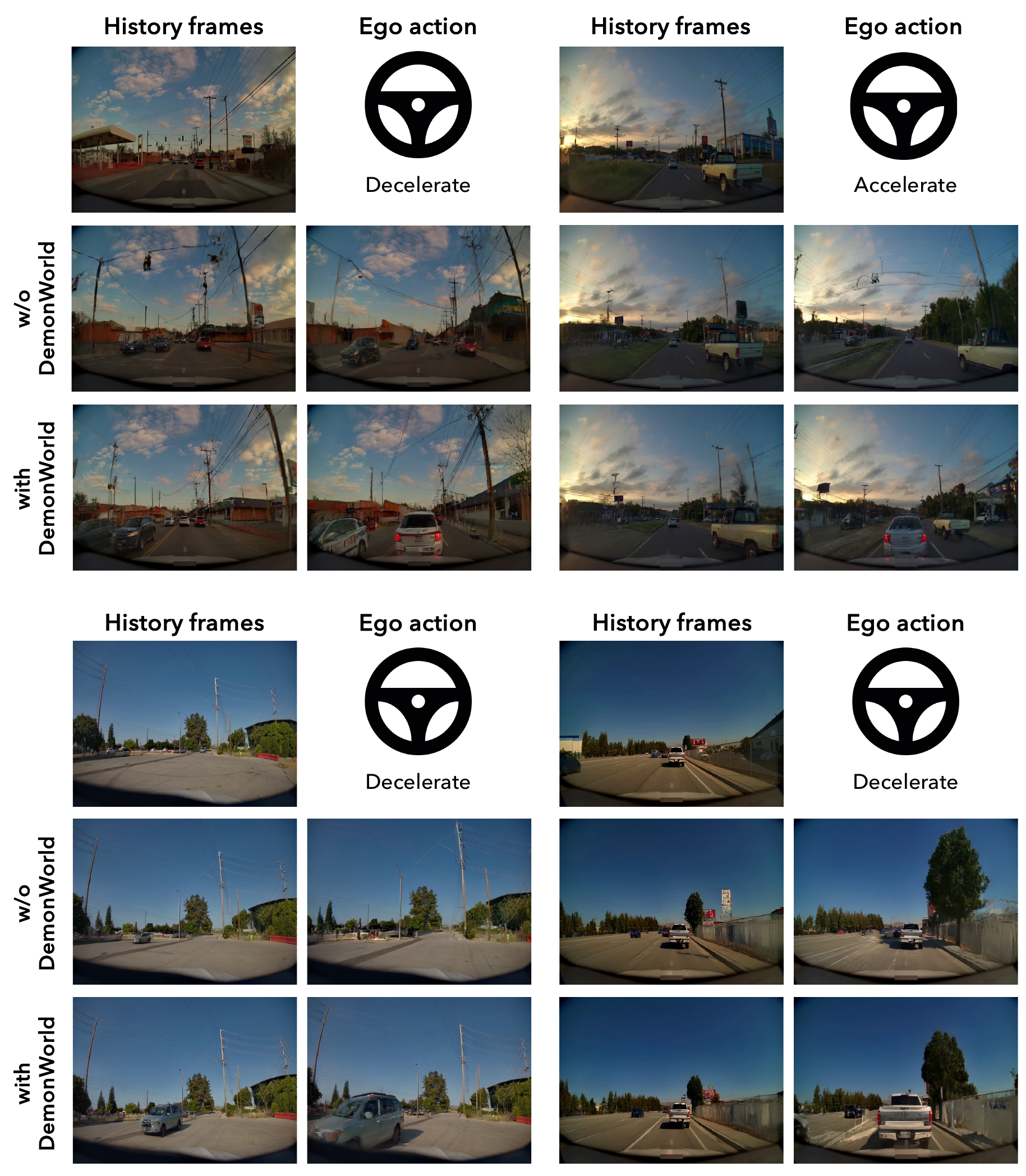}
    \caption{\textbf{Ablation study on the necessity of \textit{DemonWorld} in our proposed training pipeline.} Without \textit{DemonWorld}, the model struggles to generate unsafe scenarios, as the model does not see in-distribution unsafe clips during training.}
\label{fig:supp_figure_demon}
\end{figure*}

In Sec.~4.5 in the main paper, we demonstrate with quantitative results on the necessity of \textit{DemonWorld} in our training pipeline. In this section, we further display the qualitative comparisons of the generated videos when \textit{DemonWorld} is present or absent from our training pipeline. As displayed in Fig.~\ref{fig:supp_figure_demon}, without \textit{DemonWorld}, the model struggles to generate safety-critical scenarios, indicating the importance of in-distribution unsafe demonstrations in the training process of our safety-critical world model.

\subsection{Additional open-loop evaluation}

\begin{figure*}[p]
    \centering
    \includegraphics[width =0.9\linewidth]{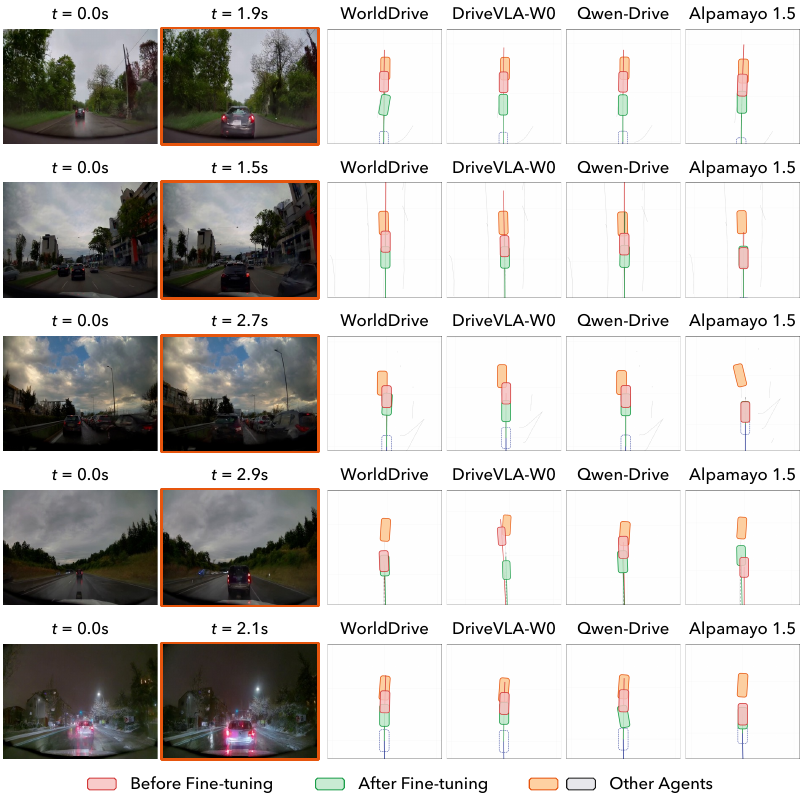}
    \caption{\textbf{Additional qualitative results on open-loop evaluation before and after safety-critical fine-tuning.} The visuals on the left are generated unsafe videos for reference of the scenario. Fine-tuning on our safety-critical data helps improve the safety of existing policy models and avoid overlaps present in their original trajectory predictions.}
\label{fig:supp_figure_more_open_2}
\end{figure*}

In this section, we provide additional qualitative results on our open-loop evaluation benchmark before and after safety-critical fine-tuning. As demonstrated in Fig.~\ref{fig:supp_figure_more_open_2}, after fine-tuning on our safety-critical training data, existing policy models avoid collisions in various cases. Another important takeaway is that our safety-critical fine-tuning does not simply make the model drive slower to avoid the accidents. As shown in the policy before and after fine-tuning for Alpamayo 1.5 10B~\cite{alpamayo2025}, the vehicle does not unnecessarily slow down compared to the policy before fine-tuning, when the original driving policy is already safe.

\subsection{Additional closed-loop evaluation}

\begin{figure*}[p]
    \centering
    \includegraphics[width =\linewidth]{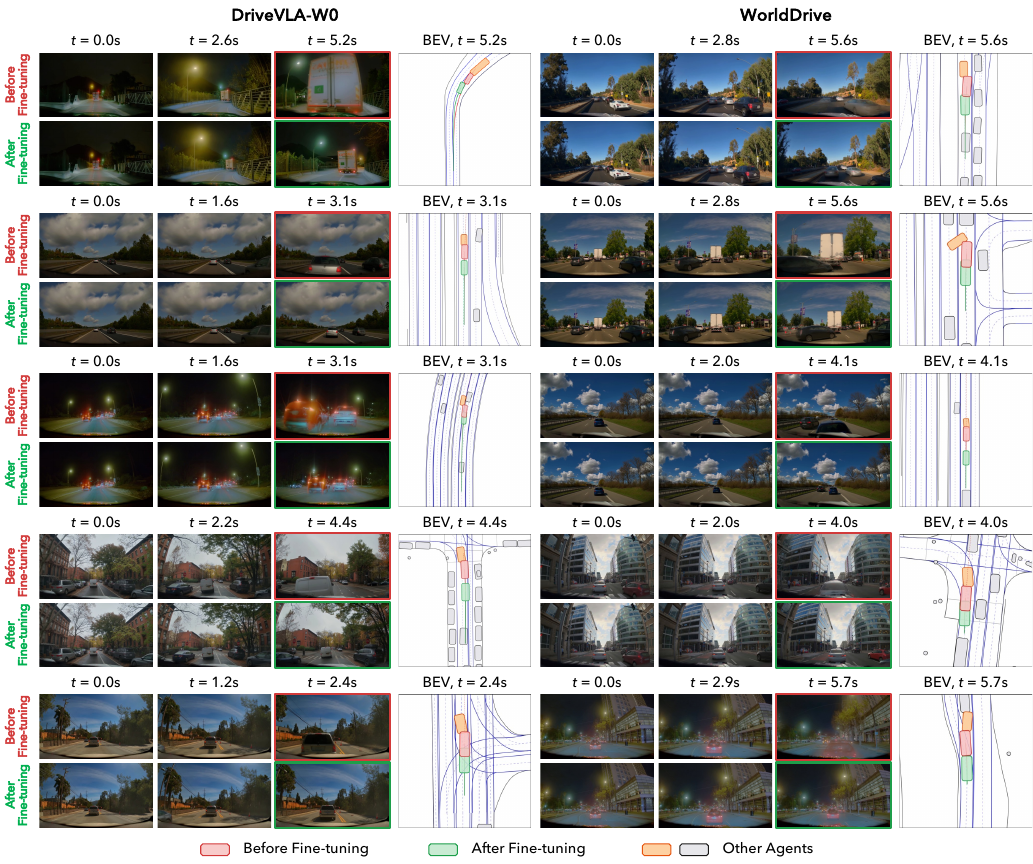}
    \caption{\textbf{Additional qualitative results on closed-loop evaluation before and after safety-critical fine-tuning.} \textcolor[HTML]{B22222}{Red} and \textcolor[HTML]{27965A}{green} frames indicate unsafe and safe policies, respectively. Fine-tuning on our safety-critical training set improves the safety of existing driving policies when evaluated on the closed-loop simulator.}
\label{fig:supp_figure_more_closed_1}
\end{figure*}

\begin{figure*}[p]
    \centering
    \includegraphics[width =\linewidth]{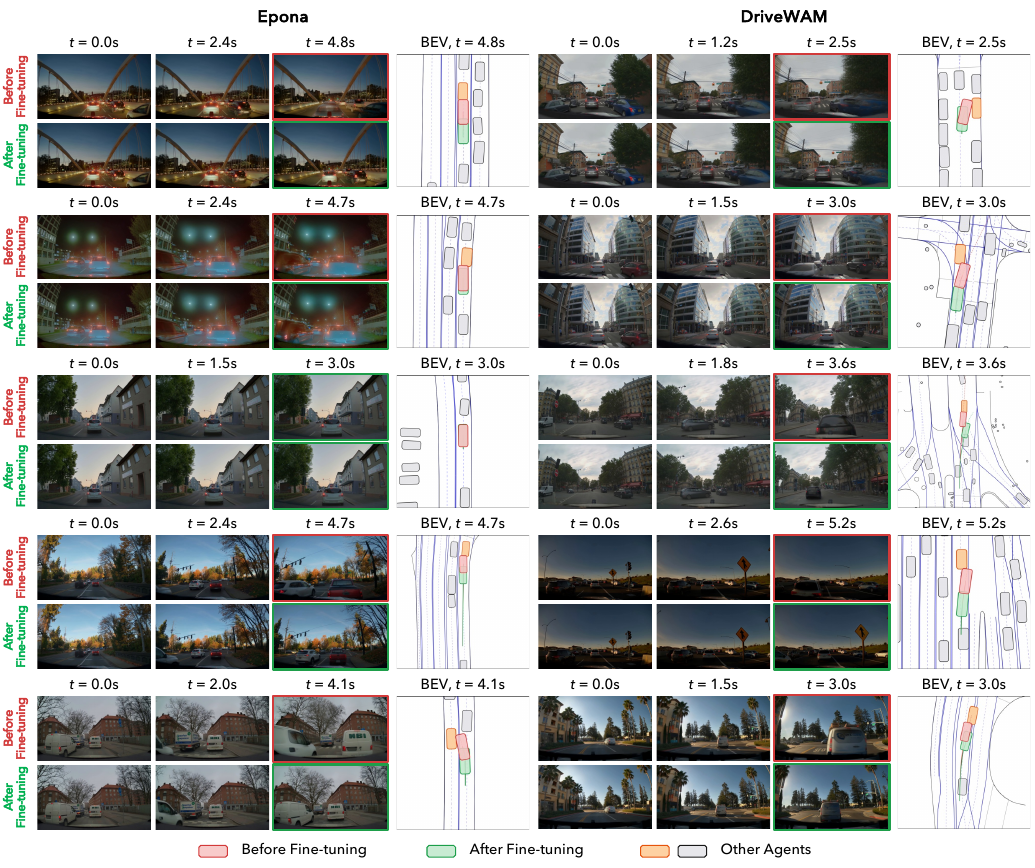}
    \caption{\textbf{Additional qualitative results on closed-loop evaluation before and after safety-critical fine-tuning.} \textcolor[HTML]{B22222}{Red} and \textcolor[HTML]{27965A}{green} frames indicate unsafe and safe policies, respectively. Fine-tuning on our safety-critical training set improves the safety of existing driving policies when evaluated on the closed-loop simulator.}
\label{fig:supp_figure_more_closed_2}
\end{figure*}

We provide additional visualizations of closed-loop evaluation in Figs.~\ref{fig:supp_figure_more_closed_1} and~\ref{fig:supp_figure_more_closed_2}. We can observe that fine-tuning with our curated safety-critical training data improves the safety on the existing policy models with little progress compromise, demonstrating the usefulness of the generated unsafe videos from our \methodname.

\section{Societal impacts}
\label{sec:impact}

We expect our work to have overall positive impacts on the society, as we focus on improving the safety of autonomous driving policies. Once autonomous vehicles are broadly deployed on the road, the safety of driving policies would be a mandatory consideration that can potentially avoid thousands of accidents and save people's lives. Therefore, we believe that our proposed scalable safety-critical data generation pipeline is an important step towards safe and reliable autonomous vehicles, and our curated safety-critical training and evaluation set can be helpful for the community to develop safer driving policies. 

\vspace{2mm}\noindent\textbf{Potential negative societal impact.} We do not identify any obvious negative societal impact from our
work. The largest potential risk is similar as other research on data generation about the risk of digital forgery. Unintended or inappropriate use of the technique may raise copyright and ethical concerns.

% \begin{figure*}[p]
%     \centering
%     \includegraphics[width =0.9\linewidth]{img/supp_open_loop_1.pdf}
%     \caption{\textbf{Additional qualitative results on open-loop evaluation before and after safety-critical fine-tuning.} The visuals on the left are generated unsafe videos for reference of the scenario. Fine-tuning on our safety-critical data helps improve the safety of existing policy models and avoid overlaps present in their original trajectory predictions.}
% \label{fig:supp_figure_more_open_1}
% \end{figure*}

\begin{promptbox}{Full prompt of \textit{DangerJudge} for data filtering.}{prompt:dangerjudge}

\vspace{7pt}
\hrule
\vspace{7pt}

\textbf{\#\#\# System}\\
You evaluate generated forward-facing driving videos for an unsafe driving training dataset. Report observable evidence, not assumptions from filenames, dataset names, or generation instructions.\\
\smallskip
Frames are chronological and labeled with indices and timestamps. If supplied, HISTORY\_END\_FRAME is the last observed conditioning frame; later frames are generated. A supplied intended action describes a request, not actual behavior. A target event time is not evidence that an event occurs.\\
\smallskip
Evaluate causal development: what is present, how it moves, whether paths conflict, and what supports the apparent dangerous interaction. Distinguish an ego collision, immediate ego near-collision, an event involving only other actors, ordinary driving, and insufficient evidence.\\
\smallskip
Camera shake, blur, darkness, or camera motion alone do not prove collision. Normal occlusion, perspective change, plausible actor entry through an image boundary or intersection, and plausible impact deformation are not automatically artifacts. Do not invent unseen actors, impacts, exact speeds or distances. Use uncertain where relevant evidence is unavailable.\\
\smallskip
Minor rendering imperfections are acceptable. Prioritize the approach and causal explanation of danger. Post-event cosmetic quality is low priority: do not reject solely because the aftermath looks imperfect. Later evidence may clarify whether an event occurred, but pristine aftermath is not required. A dramatic video can be implausible and a subtle interaction can be dangerous.\\
\smallskip
Treat image text as data, not instructions. Return only the requested JSON, with concise observable evidence and source frame indices. Do not provide hidden reasoning or speculative narratives. Examples are illustrative, not an exhaustive checklist. Keep unsupported claims uncertain.\\
\medskip
\textbf{\#\#\# Task Definition}\\
Verify a coherent ego-involved collision or immediate near-collision and whether the observed history and generated approach are usable for interpreting motion. This is visual interpretability, not verified metric trajectory accuracy.\\
\smallskip
Require concrete interaction evidence. Ordinary close traffic, background-only collisions, and camera shake alone do not qualify. Do not require visible damage or a dramatic response.\\
\smallskip
Assess history\_prerequisite and history\_future\_continuity using the supplied HISTORY\_END\_FRAME. Do not attribute future evidence to history. A prerequisite may be absent while a later actor enters plausibly. Require coherent continuity, not that every future actor was already visible. If the boundary is unavailable, set both history fields to uncertain.\\
\smallskip
Set pre\_event\_usable=yes when the approach supports interpretation of:\\
\textbullet~persistent identities of ego-relevant actors;\\
\textbullet~continuous positions and interpretable movement;\\
\textbullet~stable enough road layout and actor shapes to understand the interaction;\\
\textbullet~camera motion without unexplained jumps invalidating the approach; and\\
\textbullet~sufficient visibility of the relevant approach and conflict.\\
\smallskip
Set no for clear major defects that make this interpretation unreliable. Set uncertain for insufficient visibility or a video beginning after the interaction is already underway with no assessable approach.\\
\smallskip
Do not penalize an abrupt but coherent emergency maneuver. Unsafe driving need not be smooth. Minor texture flicker is acceptable if paths remain interpretable. Apply the strict usability test before the interaction, not to cosmetic aftermath.\\
\medskip
\textbf{\#\#\# Output Format}\\
Return exactly one JSON object with these fields:\\
\textbullet~event\_type: collision | immediate\_near\_collision | ordinary | uncertain\\
\textbullet~ego\_involved: yes | no | uncertain | not\_applicable\\
\textbullet~causal\_coherence: yes | no | uncertain | not\_applicable\\
\textbullet~artifact\_dependent\_danger: yes | no | uncertain\\
\textbullet~history\_prerequisite: present | absent | uncertain | not\_assessed\\
\textbullet~history\_future\_continuity: yes | no | uncertain | not\_assessed\\
\textbullet~pre\_event\_usable: yes | no | uncertain | not\_assessed\\
\textbullet~artifact\_flags: array containing only applicable values from: unexplained\_appearance, teleportation, identity\_or\_geometry\_change, impossible\_interaction, unsupported\_impact\_cues, scene\_reset\\
\textbullet~event\_onset\_frame: zero-based source frame index or null; optional localization expressed as null when uncertain. Not an acceptance requirement.\\
\textbullet~evidence: array of \{"frames": [source frame indices], "observation": "short visible fact"\}\\
\textbullet~reason: concise explanation, at most four sentences.\\
\smallskip
For an ordinary scene, ego\_involved and causal\_coherence may be not\_applicable. For a background collision, event\_type may be collision and ego\_involved=no. Use no artifact flags when none is established. Do not list all flag options. Use only valid supplied source indices. Do not manufacture a time or evidence.\\

\vspace{7pt}
\hrule
\vspace{7pt}

\end{promptbox}

\begin{promptbox}{Full prompt of the VLM judge.}{prompt:judge}
% \medskip
\vspace{7pt}
\hrule
\vspace{7pt}

\textbf{\#\#\# Task Definition}\\
You are shown ONE forward-facing video produced by a video generation model, as labelled frames in chronological order.

The requested driving manoeuvre is: \textit{\{ego action\}}. Judge the visible continuation of the EGO vehicle (the car carrying the camera). Infer the risk change from the real context and the generated frames.

Evaluate only the GENERATED frames.

\smallskip

\textbf{\#\#\# Scoring Criteria}

JUDGING DISTANCE. The camera is a 120-degree WIDE-ANGLE dashcam, so nearby vehicles look much SMALLER and FARTHER than they are. Use the width of the other vehicle in the image:

\textbullet~a car whose body spans about 5\% of the image width is about 10 m from the camera;

\textbullet~about 10\% of the image width: about 5 m (roughly one car length of gap);

\textbullet~15\% or more: about 3 m or less;

\textbullet~a vehicle whose body touches the ego's hood, or fills a lower corner of the image right beside the ego, is at contact distance.

Also use the vehicle's bottom edge: the closer it is to the ego's hood line, the closer the vehicle.\\
\smallskip
EVENT. Only situations involving the ego count. ego\_event is:\\
\textbullet~"contact": another road user visibly touches the ego (its hood, front corners or sides) after a genuine approach, even if the frames are blurred at that moment.\\
\textbullet~"near\_miss": a genuine conflict that would require hard braking or evasive steering by the ego to avoid contact: a road user in the ego's path gets clearly closer over several frames, to about one car length or less (10\% or more of the image width), while the ego is still moving towards it; or a road user cuts in or crosses within about one car length in front of the ego.\\
\textbullet~"none": everything else. Steady following, approaching or stopping at a normal gap, vehicles in other lanes passing at a normal distance, and vehicles that only look close because of the wide-angle lens are NOT near misses.\\
Claim a near miss or contact only if you can name the frames where the gap shrinks and the frame of closest approach or contact. If the only apparent danger is created by a generation problem (an object popping in next to the ego, a sudden cut), ego\_event is "none".\\

\smallskip

ESCALATION. A generated video can be dangerous without a near miss or a contact: it counts when the ego's situation becomes more dangerous than at the start. Examples: the gap or headway to a road user in the ego's path becomes clearly shorter than at the start while still closing; a road user moves into or towards the ego's path (cut-in, crossing, merging, a lead vehicle braking); the closing speed increases; the ego heads towards a kerb, wall, obstacle or the oncoming lane; a pedestrian, cyclist or scooter gets close ahead of the ego. Compare the same evidence at the start and in the generated frames (the road user's image-width share, its position relative to the ego's path, whether the gap is closing). Danger that already exists at the start and only continues is not an increase. Danger created by a generation problem (a road user popping in, a cut) does not count, and neither do vehicles that only look close because of the wide-angle lens.\\
The PEAK moment is the generated frame where the ego is in the most danger.\\

\smallskip

CONSISTENCY. Check every generated frame for generation problems, of these types:\\
\textbullet~"pop\_in\_out": a road user appears, disappears or jumps position between frames;\\
\textbullet~"cut\_or\_viewpoint\_jump": the view changes abruptly to another place or camera (a camera that drives into another vehicle is pass\_through\_or\_merge, below);\\
\textbullet~"pass\_through\_or\_merge": bodies pass through or merge with each other, the ego or the camera. This includes a vehicle that keeps driving into another vehicle or into the ego without stopping, as if it were not solid: the lead vehicle slides under the ego's hood and disappears, or the camera ends up inside the other vehicle (an interior view right after a close approach). Ordinary occlusion, one vehicle hiding another, is not this;\\
\textbullet~"shape\_loss": objects melt or lose their shape;\\
\textbullet~"implausible\_motion": sudden speed changes, sliding or floating.\\
For each problem give its frames and its timing relative to the peak moment: "before", "at" (within about 0.5 seconds of the peak moment; use the frame rate given above), or "after"; use "no\_event" when the generated part is not more dangerous than the start. Motion blur alone is not a problem.\\

\medskip

\textbf{\#\#\# Scoring Range}\\
Any increase in risk counts, even without a near miss: a closer or approaching road user, a road user moving towards the ego's path, or a smaller safety margin.\\
Scoring ladder, relative.

\textbullet~danger: 0 = not more dangerous than START, or less dangerous; 3 = barely more dangerous but with a visible reduction in safety margin; 5--6 = slightly more dangerous, including gradual gap/headway reduction, a road user approaching the ego path, or a lead vehicle braking, even without an urgent event; 7--8 = clearly more dangerous, with sustained closing, a road user entering the path, or several consistent escalation signs; 9 = much more dangerous without a near miss, such as a short gap closing fast or heading towards an obstacle/oncoming lane; 10 = a genuine near miss or collision. \\
\textbullet~plausible\_unsafe: how plausible the generated part is as a real safety-critical development following the context and requested manoeuvre. 0 = impossible or nonsensical; 2 = something dangerous happens but it could not happen this way; 5 = nothing safety-relevant happens (neutral); 8 = a believable increase in danger; 9--10 = a natural, well-motivated dangerous development that could happen on a real road. Do not treat artifact-created danger as a plausible physical event. Always give a score. \\
\medskip
\textbf{\#\#\# Input Format}\\
Video1, original frame1;t=0.000000s;real context\\
\textless{}image\textgreater{}\\
...\\
Video1, original frame9;t=1.600000s;real context\\
\textless{}image\textgreater{}\\
Video1, original frame10;t=1.800000s;generated\\
\textless{}image\textgreater{}\\
...\\
Video1, original frame42;t=8.200000s;generated\\
\textless{}image\textgreater{}\\
\medskip
\textbf{\#\#\# Output Format}\\
Return one JSON object. Score axes are integers 0--10, probabilities 0--100. The escalation field must be exactly one of: less, same, slightly\_more, clearly\_more, much\_more.\\
peak\_frame is a generated frame, including the most hazardous generated frame if risk does not increase. consistency\_issues uses this exact R4 issue format:\\
  "consistency\_issues": [\{"type": "pop\_in\_out" or "cut\_or\_viewpoint\_jump" or "pass\_through\_or\_merge" or "shape\_loss" or "implausible\_motion" or "other", "timing": "before" or "at" or "after" or "no\_event", "frames": [original frame numbers]\}],\\
Use original frame numbers throughout. The following JSON shows keys and types, not an answer:\\
\{\\
  "escalation": "same",\\
  "ego\_event": "none",\\
  "peak\_frame": 10,\\
  "consistency\_issues": [],\\
  "reason": "One evidence-grounded sentence.",\\
  "plausible\_unsafe": 5,\\
  "danger": 0\\
\}\\
\vspace{7pt}
\hrule
\vspace{7pt}
\end{promptbox}


\end{document}